\documentclass[10pt,twocolumn,letterpaper]{article}
\usepackage[pagenumbers]{cvpr}
\usepackage[margin=1.04in,includefoot]{geometry}

\usepackage[T1]{fontenc}
\usepackage{amsfonts}
\usepackage{array}
\usepackage{multirow}
\usepackage{microtype}
\usepackage{placeins}
\usepackage{algorithm}
\usepackage{algpseudocode}
\definecolor{cvprblue}{rgb}{0.21,0.49,0.74}
\usepackage[pagebackref,hypertexnames=false,breaklinks,colorlinks,allcolors=cvprblue]{hyperref}
\def\confName{CVPR}
\def\confYear{2027}

\newtheorem{definition}{Definition}
\newtheorem{proposition}{Proposition}

\newcommand{\runin}[1]{\textit{#1:}\ }
\newcounter{propart}
\renewcommand{\thepropart}{\roman{propart}}
\newcommand{\pitem}[2]{%
  \refstepcounter{propart}%
  \item[\textup{(\thepropart)}]\label{#1}\emph{#2}}
\newcommand{\pref}[1]{\textup{(\ref{#1})}}
\title{CARPO: Calibrated Affective Reasoning Policy Optimization\\ for Multimodal Emotion Recognition}
\author{%
  Haobo Liang\textsuperscript{1}, Changsheng Ma\textsuperscript{1,*},
  Jiajie Jing\textsuperscript{2}, Baozhen An\textsuperscript{1}\\
  Kai Li\textsuperscript{1}, Bin Hu\textsuperscript{3,1},
  Minqiang Yang\textsuperscript{1,*}\\[4pt]
  {\normalsize \textsuperscript{1}School of Information Science and Engineering, Lanzhou University, Lanzhou, China}\\
  {\normalsize \textsuperscript{2}Xi'an University of Electronic Science and Technology, China}\\
  {\normalsize \textsuperscript{3}Beijing Institute of Technology, China}\\[2pt]
  {\normalsize \href{mailto:lianghb2026@lzu.edu.cn}{lianghb2026@lzu.edu.cn}}\\[2pt]
  {\small \textsuperscript{*}Corresponding authors}
}
\begin{document}
\maketitle

\begin{abstract}
Reinforcement learning with Group Relative Policy Optimization (GRPO) has improved the reasoning capabilities of multimodal large language models, yet transferring it to emotion reasoning remains difficult. Discrete hard-label rewards cannot capture the continuous and subjective nature of human affect, while unconstrained process rewards reinforce reasoning that is logically coherent but factually incorrect. We identify two interconnected failure modes: reasoning--answer inconsistency and coherent hallucination. To address them, we propose CARPO (Calibrated Affective Reasoning Policy Optimization), a GRPO-based reinforcement learning framework that anchors reasoning consistency in prediction correctness. Its core mechanism, correctness-anchored adaptive modulation, gates the consistency reward quadratically by classification evidence, so that coherence is credited in proportion to correctness rather than independently of it, and requires neither a learned reward model nor an external verifier. Two components supply the quantities this gate acts on. Hierarchical minimal-sufficient evidence distillation compresses free-text reasoning into quantifiable, causally grounded intermediate states, forming an information bottleneck. On these states, process self-consistency measures agreement among cue-level affect, candidate distributions, and the final prediction on the continuous valence--arousal (VA) manifold, while a peak penalty acts as an uncertainty calibrator that keeps plausible ambiguity instead of unwarranted certainty. Experiments on multiple benchmarks demonstrate that CARPO achieves state-of-the-art emotion recognition with competitive reasoning quality, with ablations showing that the correctness gate and the peak penalty each contribute to the imbalance-sensitive metrics.
\end{abstract}

\section{Introduction}
\label{sec:intro}

Understanding human emotion from multimodal observation requires inferring latent affective states from cues that are subtle, transient, and strongly context-dependent~\cite{busso2008iemocap,poria2019meld}. Recent multimodal large language models (MLLMs) have shifted the paradigm from categorical recognition toward explainable emotional reasoning~\cite{cheng2024emotionllama,peng2026emotionllamav2,lian2025affectgpt}. Generating a plausible explanation, however, does not guarantee that the underlying reasoning is faithful to the evidence or internally consistent with the decision it accompanies~\cite{jacovi2020faithfulness,turpin2023unfaithful,lanham2023measuring}. Reinforcement learning (RL), particularly Group Relative Policy Optimization (GRPO)~\cite{shao2024deepseekmath}, has consequently been adopted to advance reasoning beyond what supervised fine-tuning attains~\cite{deepseekai2025deepseek,zhao2025r1omni,lian2025affectgptr1}. Applying RL to emotion reasoning, however, exposes a tension between rewarding coherent explanations and establishing that their conclusions are correct.

\begin{figure*}[t]
	\centering
	\includegraphics[width=0.72\textwidth]{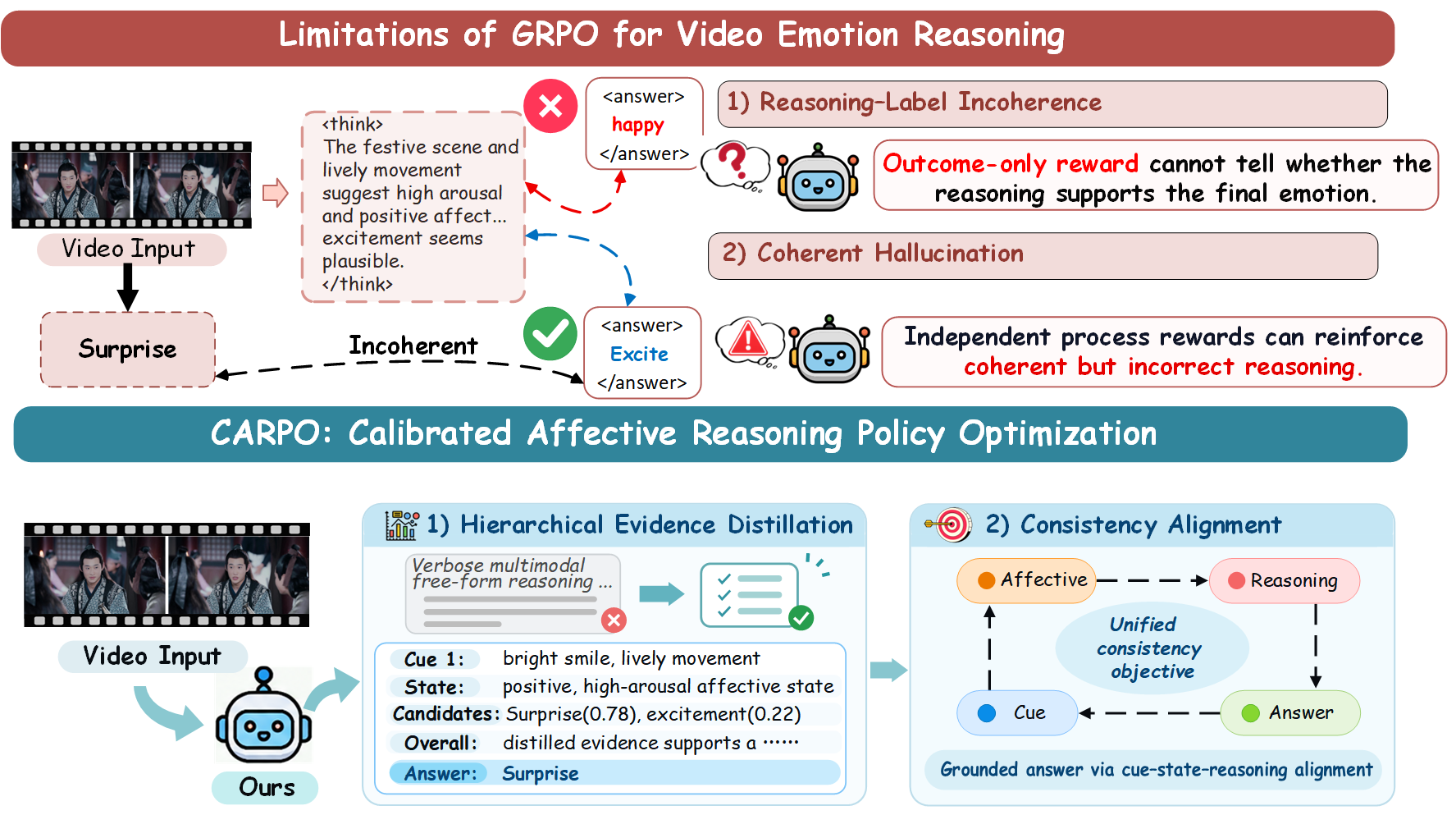}
	\caption{Motivation. Outcome-only rewards leave reasoning unconstrained (\emph{reasoning--answer inconsistency}); independent process rewards reinforce coherent yet incorrect reasoning (\emph{coherent hallucination}). CARPO aligns structured affective evidence with the prediction under a correctness-conditioned objective.}
	\label{fig:motivation}
\end{figure*}

Fig.~\ref{fig:motivation} shows how this tension materializes as two failure modes. \textbf{(1) Reasoning--answer inconsistency.} Outcome rewards are derived from discrete hard labels. They neither capture the continuous and subjective nature of affect~\cite{russell1980circumplex,lian2025ovmer} nor constrain the intermediate evidence, so the assembled cues may point to one emotion while the answer names another. \textbf{(2) Coherent hallucination.} The natural remedy is process supervision~\cite{lightman2024verify}, which recent emotional-reasoning methods supply through grounding, coherence, and explanation rewards~\cite{fang2026emor3,zhao2026emotionreasoner}. In affective reasoning, however, this remedy triggers a second and task-specific failure. Unlike mathematics or program synthesis, where predictions are checked against symbolic answers or executable tests, emotion reasoning admits multiple interpretation paths that are each logically coherent yet affectively divergent. When process consistency is optimized independently of outcome correctness, additive process rewards therefore sustain \emph{hallucination attractors}: reward regions in which a wrong trajectory keeps earning more for becoming more coherent. Such a divergence between a high proxy reward and the intended objective is consistent with reward overoptimization~\cite{gao2023scaling}.

These two failure modes expose the distinction between \emph{being consistent} and \emph{being consistently correct}. They raise the central question of this paper: how can reasoning consistency be coupled to reliable evidence of correctness, so that the return to coherence is conditioned on correctness rather than granted independently of it?

Three research threads converge on this question. \emph{(i) RL for affective reasoning} has made reward design central to how a model selects and interprets affective evidence: R1-Omni optimizes emotion accuracy and output format~\cite{zhao2025r1omni}, AffectGPT-R1 aligns open-vocabulary predictions with emotion-wheel rewards~\cite{lian2025affectgptr1}, and EMO-R3 and EmotionReasoner add reflective visual--text consistency and explanation-aware rewards on top of outcome feedback~\cite{fang2026emor3,zhao2026emotionreasoner}, while preference optimization grounds explanations in human judgments~\cite{liang2024aligncap,chaubey2026avere}. \emph{(ii) Correctness-conditioned process rewards} have begun to appear: EmotionThinker reweights a learned reasoning-quality reward by its alignment with outcome correctness~\cite{wang2026emotionthinker}, and DSPO injects a context-grounded VAD prior with counterfactual visual intervention~\cite{ye2026dspo}; yet none removes the additive incentive under which a coherent but incorrect trajectory still earns a process bonus. \emph{(iii) Continuous affective representation and structured compression} supply, respectively, the geometry in which affective agreement is measurable~\cite{russell1980circumplex,warriner2013norms,buechel2017emobank} and the intermediate states on which it can be computed~\cite{tishby1999information,alemi2017deep,seo2026tca}.

\begin{figure*}[!t]
\centering
\includegraphics[width=0.75\textwidth]{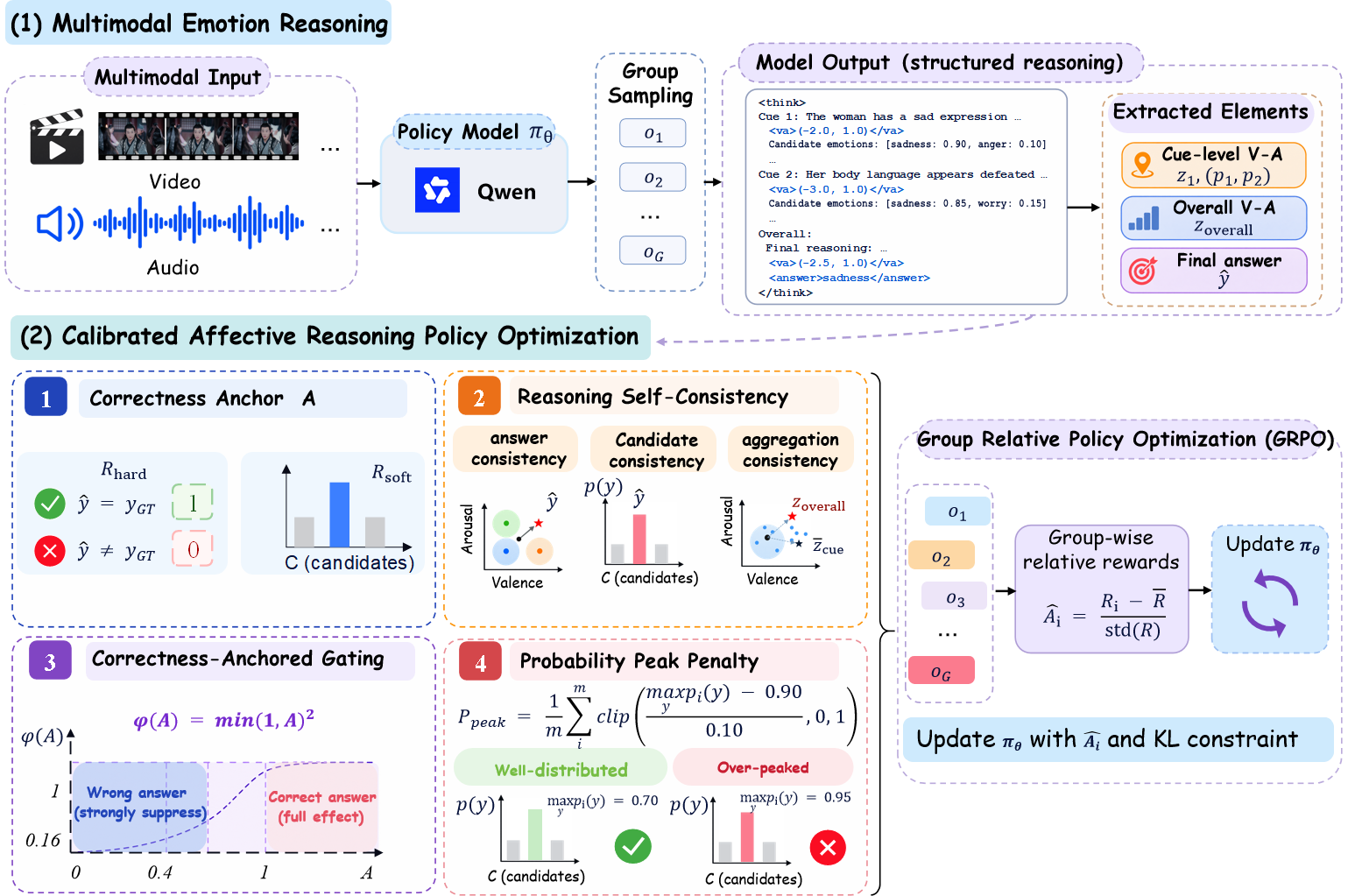}
\caption{Overview of CARPO. \emph{(1)} The policy samples structured reasoning trajectories, which the distillation of Sec.~\ref{sec:distill} parses into cue-level VA states, an aggregated VA state, and the final answer. \emph{(2)} These elements feed four reward terms: the correctness anchor $A$ (panel 1), the three-term self-consistency $S$ (panel 2), the quadratic gate $\varphi(A)=\min(1,A)^2$ (panel 3), and the peak penalty $P_{\mathrm{peak}}$ (panel 4). The total reward $R=A+\varphi(A)\,S-P_{\mathrm{peak}}$ drives the GRPO update of $\pi_\theta$.}
\label{fig:overview}
\end{figure*}

To address these limitations, we propose Calibrated Affective Reasoning Policy Optimization (CARPO), a novel reinforcement learning framework built on GRPO and specifically tailored to emotion reasoning. First, we introduce evidence distillation into the emotion recognition paradigm: reasoning is compressed along the causal chain from cues to decision, and only causally sufficient evidence is retained, forming an information bottleneck that suppresses the noise admitted by an unconstrained representational space. Second, anchored on this bottleneck, we construct a consistency loop on the continuous valence--arousal (VA) manifold grounded in psychological modeling~\cite{russell1980circumplex,buechel2017emobank}, in which cue-level affective states, candidate distributions, and the final answer verify one another; penalizing over-peaked candidates preserves the ambiguity that genuine affect admits, preventing the policy from collapsing onto unwarranted certainty~\cite{pereyra2017regularizing,guo2017calibration}. Finally, we propose \emph{correctness-anchored adaptive modulation}, which separates the reward levels of incorrect and correct trajectories on the reward landscape, reshaping the composition so that the return to coherence is conditioned on classification evidence rather than granted independently of it. Fig.~\ref{fig:overview} summarizes the resulting architecture and reward flow. 
Our main contributions are summarized as follows.
\begin{itemize}
\item \textbf{Theoretical identification.} We identify coherent hallucination as a fundamental flaw of applying independent process supervision to subjective tasks, and characterize it on the reward landscape: an additive composition leaves the reward levels of incorrect and correct trajectories interleaved, so coherence is rewarded on wrong answers at a rate that does not depend on correctness.
\item \textbf{Methodological innovation (CARPO).} We propose CARPO, a GRPO-based reinforcement learning framework that anchors reasoning consistency in prediction correctness. Correctness-anchored adaptive modulation gates the self-consistency reward quadratically by classification evidence, provably capping the process reward of any incorrect trajectory at $\lambda^2$ while reducing to an identity on correct ones, so no accuracy--consistency trade-off is introduced. VA-guided process self-consistency further aligns cue-level affective states, candidate distributions, and the final prediction, and its soft-candidate regularization preserves plausible affective uncertainty instead of collapsing onto unwarranted certainty.
\item \textbf{Structural enabler and evaluation.} We introduce a hierarchical minimal-sufficient evidence distillation that acts as an information bottleneck, providing a causally grounded and quantifiable basis for process reward computation. Across four benchmarks, CARPO reaches 81.51\% accuracy and an 83.79\% official Hit Rate on MER2023, transfers zero-shot to MER2025, and ranks first on explanation quality under the EMER/ERI protocol.
\end{itemize}

\section{The CARPO Framework}
\label{sec:method}

CARPO breaks the independence assumption between process consistency and outcome correctness, separating the reward landscape of incorrect trajectories from that of correct ones. We formalize the GRPO-based affective reasoning paradigm and then introduce three tightly coupled components: hierarchical minimal-sufficient evidence distillation, which renders intermediate states quantifiable; VA-guided process self-consistency, which provides continuous topological alignment; and correctness-anchored adaptive modulation, whose quadratic gate separates the two reward bands.

\subsection{Preliminaries: GRPO for Affective Reasoning}
\label{sec:grpo}

Given a multimodal input $x$ comprising visual, acoustic, and textual cues, the policy $\pi_\theta$ autoregressively generates a reasoning trajectory $r=(s_1,\dots,s_T)$ and a discrete emotion prediction $\hat{y}$. Under GRPO, a group of $G$ trajectories $\{r_i\}_{i=1}^{G}$ is sampled from $\pi_{\theta_{\mathrm{old}}}$ per input, and the update maximizes
\begin{multline}
\label{eq:grpo}
\mathcal{J}_{\mathrm{GRPO}}(\theta)
=\mathbb{E}\Big[\tfrac{1}{G}\sum_{i=1}^{G}\min\big(\rho_i\hat{A}_i,\mathrm{clip}(\rho_i,1-\epsilon,1+\epsilon)\hat{A}_i\big)\\
-\beta D_{\mathrm{KL}}[\pi_\theta\,\|\,\pi_{\mathrm{ref}}]\Big],
\end{multline}
where $\rho_i=\pi_\theta(r_i\mid x)/\pi_{\theta_{\mathrm{old}}}(r_i\mid x)$ and $\hat{A}_i$ is the normalized group-relative advantage. Conventionally $R(r_i)$ depends only on the match between $\hat{y}_i$ and $y_{\mathrm{GT}}$; such sparse, discrete feedback leaves the reasoning chain unconstrained and produces the misalignment of Fig.~\ref{fig:motivation}. CARPO reconstructs both the reward and the intermediate-state representation so that $\hat{A}_i$ reflects the non-linear coupling between process quality and outcome correctness. We name the pathology this reconstruction removes:

\begin{definition}[Hallucination attractor]
\label{def:attractor}
Let $\Omega_{\mathrm{w}}$ be the incorrect region of the anchor--consistency plane ($A\le\lambda$) and $\Omega_{\mathrm{c}}$ the correct one ($A\ge1$), where the anchor $A$ and the soft-evidence weight $\lambda$ are constructed in Sec.~\ref{sec:modulation} and $R$ is viewed as a function of $(A,S)$. A reward composition admits a \emph{hallucination attractor} if the level bands of the two regions interleave, $\max_{\Omega_{\mathrm{w}}}R\ge\min_{\Omega_{\mathrm{c}}}R$: a coherent but incorrect trajectory then occupies reward levels that correct ones need not exceed, and coherence is rewarded independently of correctness.
\end{definition}

\subsection{Hierarchical Minimal-Sufficient Evidence Distillation}
\label{sec:distill}

Standard GRPO scores a trajectory only at its endpoint, so the intermediate text is free-form and offers no stable quantity on which a process reward could be computed. For process supervision to be both computable and causally meaningful, free-text reasoning must first become structured, quantifiable intermediate states. Inspired by Think--Compress--Answer~\cite{seo2026tca}, we impose an \emph{information bottleneck}~\cite{tishby1999information,alemi2017deep} that discards redundant modifiers and retains only the evidence causally sufficient for the decision:

\begin{definition}
\label{def:traj}
\textbf{(Structured affective reasoning trajectory)}\par
A trajectory $r$ is \emph{structured} if it factorizes into three stages:
\begin{itemize}
\item \textbf{Cue extraction.} Identify the key affective representation units (e.g., facial action units, prosodic features) and output a cue set $\mathcal{C}=\{c_1,\dots,c_K\}$.
\item \textbf{Affective mapping.} Map each cue $c_k$ to a continuous VA coordinate $v_k \in [-5, 5] \times [0, 5]$ with a soft candidate distribution $p_k\in\Delta^{N-1}$ over the $N$ emotion categories, connecting discrete cues to the continuous affective manifold.
\item \textbf{Decision aggregation.} Aggregate $\{(v_k,p_k)\}_{k=1}^{K}$ into a global affective state and derive $\hat{y}$.
\end{itemize}
\end{definition}

The cardinality of the per-cue candidate set, that is, the width of the bottleneck, is a calibrated design choice rather than a free convenience: Sec.~\ref{sec:ablation} shows that over-dispersion is as harmful as the over-confidence suppressed by soft-candidate regularization. Distillation makes every intermediate variable $(v_k,p_k)$ a minimal sufficient statistic for the decision and builds a strict causal graph, so that process consistency is measured among ``cue--state--decision'' nodes rather than in vague natural-language space.

\subsection{VA-Guided Process Self-Consistency with Soft-Candidate Regularization}
\label{sec:consistency}

Building on Definition~\ref{def:traj}, we define the self-consistency reward $S$ on the continuous VA manifold as the aggregate of three complementary terms. Write $z_k \equiv v_k$ for the VA coordinate of cue $c_k$. Let $z_{\mathrm{overall}}$ be the aggregated VA state, $\bar{z}_{\mathrm{cue}} = \frac{1}{K}\sum_{k=1}^{K} z_k$ the cue-level mean, $z_{\mathrm{proto}}(\hat{y})$ the VA prototype of the predicted emotion, and $D_{\max} = 5\sqrt{5}$ the diameter of the VA domain of Definition~\ref{def:traj}:
\begin{equation}
	\begin{split}
		S(r) = \frac{1}{3}\Bigg[&\left(1 - \frac{d\!\left(z_{\mathrm{overall}},\, z_{\mathrm{proto}}(\hat{y})\right)}{D_{\max}}\right)\\
		&+ p(y=\hat{y}\mid \mathcal{C})\\
		&+ \left(1 - \frac{d\!\left(z_{\mathrm{overall}},\, \bar{z}_{\mathrm{cue}}\right)}{D_{\max}}\right)\Bigg],
	\end{split}
	\label{eq:cons}
\end{equation}
where $d(\cdot,\cdot)$ is the Euclidean distance in VA space and $p(y=\hat{y}\mid \mathcal{C}) = \frac{1}{K}\sum_{k=1}^{K} p_k(\hat{y})$ is the support the global candidate distribution assigns to the final answer. The three terms require, respectively, that the aggregated state lie close to the prototype of the predicted emotion (\emph{VA--answer consistency}), that the answer agree with the cue-aggregated candidates (\emph{candidate--answer consistency}), and that aggregation not drift from the evidence it summarizes (\emph{VA-aggregation consistency}).

\runin{Peak penalty against deterministic collapse}
RL optimization drives policies toward low-entropy determinism, which on subjective tasks surfaces as overconfident errors at ambiguous emotion boundaries. We therefore penalize over-concentrated candidate distributions:
\begin{equation}
	P_{\mathrm{peak}}(r) = \frac{1}{K}\sum_{k=1}^{K} \mathrm{clip}\!\left(\frac{\max_{y} p_k(y) - \tau_{\mathrm{peak}}}{w_{\mathrm{peak}}},\, 0,\, 1\right),
	\label{eq:peak}
\end{equation}
where $\tau_{\mathrm{peak}}$ is an activation threshold and $w_{\mathrm{peak}}$ a ramp width (values in Supplementary Sec.~E.3). The term is not a source of randomness but an uncertainty calibrator: it activates only when a cue distribution collapses onto a single peak, preserving plausible ambiguity among semantically adjacent emotions. Together, the two terms change what the process reward certifies. It no longer asks whether a rationale reads coherently, but whether the cue-level states, the candidate distributions, and the aggregated decision stay topologically aligned with one another while retaining calibrated uncertainty.

\subsection{Correctness-Anchored Adaptive Modulation}
\label{sec:modulation}

Used independently, the rewards above instantiate the attractors of Definition~\ref{def:attractor}. We remove this incentive by multiplicative gating.

\runin{Construction of the correctness anchor}
We fuse hard labels with soft evidence into an anchor $A(r) \in [0, 1+\lambda]$:
\begin{equation}
	A(r) = R_{\mathrm{hard}} + \lambda\, R_{\mathrm{soft}},
	\label{eq:anchor}
\end{equation}
where $R_{\mathrm{hard}} = \mathbb{I}(\hat{y} = y_{\mathrm{GT}})$, $R_{\mathrm{soft}} = \frac{1}{K}\sum_{k=1}^{K} p_k(y_{\mathrm{GT}})$ is the mean probability the per-cue candidates assign to the ground truth, and $\lambda \in [0,1]$ balances the soft evidence (value in Supplementary Sec.~E.3). When the prediction is wrong, $A \leq \lambda$; when correct, $A \geq 1$ and grows with soft support, yielding a correctness signal that varies continuously with the soft evidence.

\runin{Quadratic gating and landscape reshaping}
We gate $S$ of~\eqref{eq:cons} by $\varphi(A) = \min(1, A)^2$:
\begin{equation}
	R_{\mathrm{process}}(r) = \varphi(A)\, S(r) = \min(1, A)^2\, S(r).
	\label{eq:process}
\end{equation}
The quadratic form is essential to this separation. Proposition~1 (Supplementary Sec.~B) shows that the gate leaves the peak of the incorrect region exactly where the additive composition puts it, at the corner $(A,S)=(\lambda,1)$, and instead lowers it below the floor of the correct region. The two level bands separate by a reward gap of $1-\lambda-\lambda^2$ that no level set crosses, so the attractor of Definition~\ref{def:attractor} is suppressed rather than merely penalized, while on correct predictions the gate acts as an identity and costs no accuracy--consistency trade-off. The reshaping is also directional: within the incorrect region the reward trades coherence for correctness at a rate capped by $\lambda^2$, against the constant $\gamma$ of the additive composition, so ascent there is confined to a narrow wedge about the anchor axis. Improving a wrong answer becomes cheap in coherence and expensive in evidence, an asymmetry consistent with the graded nature of affect.

\begin{figure*}[!t]
	\centering
	\includegraphics[width=0.75\textwidth]{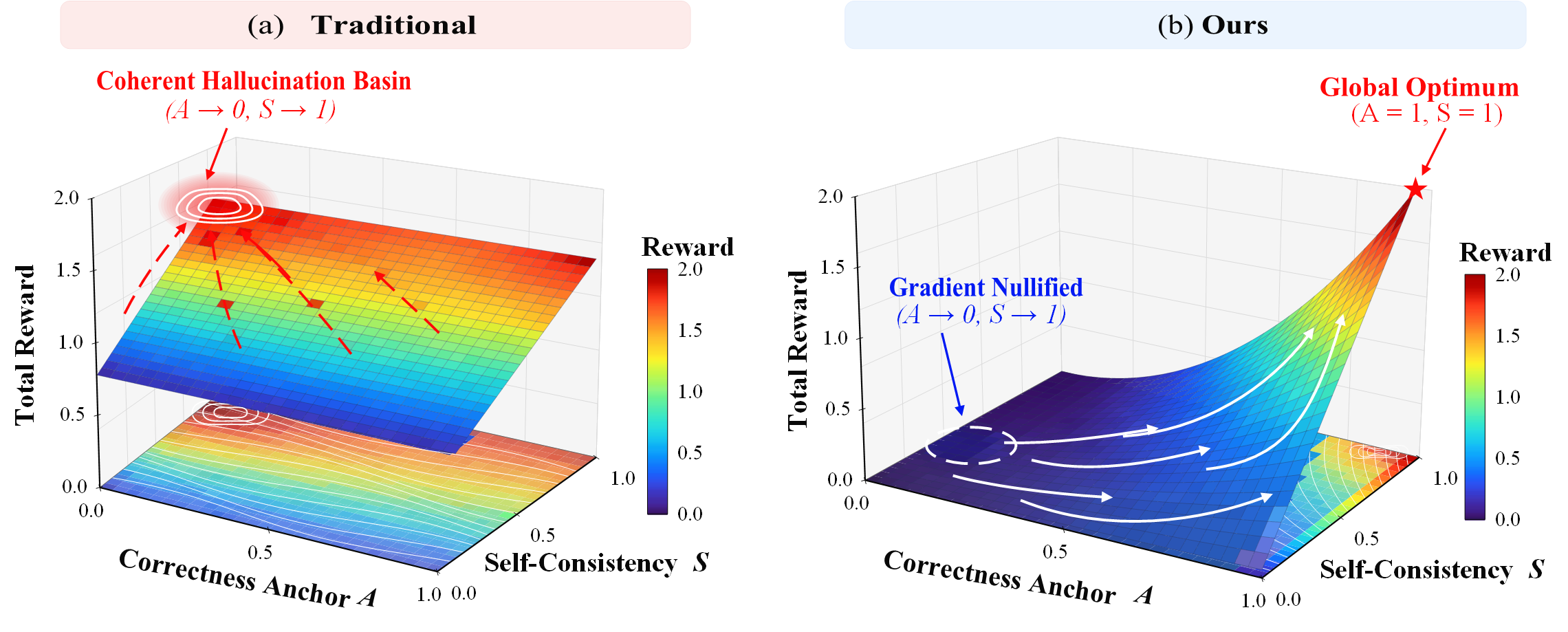}
	\caption{Reward landscapes over the anchor $A$ and consistency $S$. \emph{(a)} Additive composition: the peak of the incorrect region lies above the floor of the correct one, so the level bands interleave and coherence remains rewarded on wrong answers (Definition~1). \emph{(b)} CARPO: the same peak is lowered below that floor, the bands separate by a gap no level set crosses, and $R$ attains its maximum at $(1+\lambda,\,1)$ since $\varphi$ saturates for $A\ge1$ (Prop.~1).}
	\label{fig:landscape}
\end{figure*}

\runin{Total reward}
Combining the anchor, the gated process reward, and the peak penalty gives
\begin{equation}
	R(r) = A(r) + \varphi(A)\, S(r) - P_{\mathrm{peak}}(r).
	\label{eq:total}
\end{equation}
The terms do not enter on equal footing: outcome correctness is additive as in standard GRPO, augmented by soft ground-truth support, while process consistency enters only through $\varphi(A)$; the peak penalty acts outside the gate, discouraging overconfidence even on trajectories the gate suppresses. Invalid or truncated trajectories receive a fixed negative reward (Supplementary Sec.~E.3). The additive composition this replaces, $R_{\mathrm{outcome}}+\gamma R_{\mathrm{process}}$, leaves its level bands interleaved and therefore still admits the attractor of Definition~\ref{def:attractor} (Fig.~\ref{fig:landscape}). The complete training procedure that combines these reward terms with the GRPO update is given in Algorithm~1 (Supplementary Sec.~C).

\section{Experiments}
\label{sec:exp}

We evaluate recognition, reasoning generalization, explanation quality, and the theoretical predictions of Sec.~\ref{sec:method}; detailed dataset, baseline, training, and ablation configurations are in Supplementary Secs.~E.1--E.4, and full result analyses in Supplementary Sec.~D.

\subsection{Experimental Setup}
\label{sec:setup}

We evaluate on four benchmarks (Supplementary Sec.~E.1): MER2023~\cite{lian2023mer} on its official MER-MULTI test set, reporting Hit Rate and Accuracy; MER2025 Track~1~\cite{lian2025mer} on its official MER-SEMI test set, reporting accuracy (ACC) and weighted average F1 (WAF); MME-Emotion~\cite{zhang2025mme}, reporting recognition, reasoning, and composite chain-of-thought (CoT) scores over noisy, semantic, multi-label, and fine-grained subtasks; and EMER/ERI~\cite{lian2023explainable}, reporting Clue and Label Overlap scored by an LLM judge against human-verified references. MELD~\cite{poria2019meld} serves as a cross-dataset check. We compare against general multimodal models, emotion-specific supervised fine-tuning models, and RL-enhanced reasoning models, plus closed-source systems on MME-Emotion and EMER/ERI; all comparison numbers come from public papers or official leaderboards (Supplementary Sec.~E.2). CARPO is built on Qwen2.5-Omni-7B with audio--visual input and trained with GRPO; training and reward hyperparameters are listed in Supplementary Sec.~E.3 and ablation configurations in Sec.~E.4.

\subsection{Main Results on Emotion Recognition}
\label{sec:main_results}

On MER2023 (Table~\ref{tab:mer_hit}), CARPO attains the best Hit Rate (83.79\%) among ten baselines spanning 0.5B--13B parameters, ahead of the strongest open-source baseline Nano-EmoX (79.09) and of AffectGPT (77.85), and the highest MELD Hit Rate (58.17\%). Two patterns are informative beyond the margin itself. First, scaling the backbone does not close the gap: moving from MiniCPM-V-2.6 (46.67) to Qwen2.5-VL-7B (62.94) improves Hit considerably, yet still leaves a wide margin to CARPO, which indicates that the gain originates in the optimization objective rather than in representation capacity. Second, although CARPO never reads the transcript, it surpasses every trimodal AVT baseline including the 13B SALMONN (51.41), as well as R1-Omni (58.30), the only other audio--visual RL method in the table; correctness-anchored modulation therefore appears to extract affective evidence that is already present in the audiovisual signal rather than to rely on textual shortcuts. Full per-baseline discussion is in Supplementary Sec.~D.1.

\begin{table}[!ht]
\centering
\caption{Results (\%) on MER2023 (Hit) and MELD (Hit). \emph{Backbone}: billions of parameters; \emph{Modality}: A/V/T $=$ audio/visual/transcript. CARPO uses only AV yet surpasses every AVT baseline on MER2023.}
\label{tab:mer_hit}
\footnotesize
\setlength{\tabcolsep}{3.5pt}
\begin{tabular}{@{}llccc@{}}
\toprule
 & & & \multicolumn{1}{c}{MER2023} & \multicolumn{1}{c}{MELD} \\
\cmidrule(lr){4-4}\cmidrule(lr){5-5}
Method & Backbone & Modality & Hit $\uparrow$ & Hit $\uparrow$ \\
\midrule
SALMONN              & 13  & AT  & 51.41 & 46.74 \\
MobileVLM V2-1.7B    & 1.4 & VT  & 36.65 & 33.37 \\
Emotion-LLaMA        & 7   & AVT & 59.38 & 46.76 \\
MiniCPM-V-2.6-8B     & 7   & VT  & 46.67 & 40.27 \\
Qwen2-VL-7B          & 7   & VT  & 59.81 & 48.05 \\
Qwen2.5-VL-7B        & 7   & VT  & 62.94 & 54.65 \\
R1-Omni              & 0.5 & AV  & 58.30 & 40.87 \\
Qwen2.5-Omni-7B      & 7   & AVT & 70.84 & 55.85 \\
AffectGPT            & 7   & AVT & 77.85 & 56.87 \\
Nano-EmoX            & 1.5 & AVT & 79.09 & 56.55 \\
\midrule
CARPO (Ours)         & 7   & AV  & \textbf{83.79} & \textbf{58.17} \\
\bottomrule
\end{tabular}
\end{table}

On the MER-SEMI test set of MER2025 Track~1 (Table~\ref{tab:mer2025}), CARPO again ranks first, with 82.72\% ACC and 82.59\% WAF. The baselines indicate where the difficulty lies. No single modality carries sufficient affective evidence: the strongest acoustic encoder (HuBERT-large, 72.90) stays well below the trimodal official system (78.77), and a text-only model falls further behind (BLOOM-7B, 53.08). Substituting an omni-modal LLM does not by itself solve the problem either, since Qwen2.5-Omni-3B (54.24) scores below the acoustic baseline. Notably, CARPO is trained only on MER2023 and evaluated zero-shot on MER-SEMI, yet surpasses the official AVT system on both metrics while consuming two modalities instead of three, which supports the transferability of the reward composition to a new dataset and a new label taxonomy rather than dataset-specific tuning.

\begin{table}[!ht]
\centering
\caption{Classification results (\%) on MER2025 Track~1 (MER-SEMI). CARPO is trained only on MER2023 and evaluated zero-shot. \emph{Mod.}: A/V/T $=$ audio/visual/transcript; AVT $=$ trimodal fusion.}
\label{tab:mer2025}
\small
\setlength{\tabcolsep}{4pt}
\begin{tabular}{lccc}
\toprule
Method & Mod. & ACC $\uparrow$ & WAF $\uparrow$  \\
\midrule
CLIP-large          & V   & 61.08 & 60.50 \\
Whisper-large       & A   & 67.05 & 66.52  \\
HuBERT-large        & A   & 72.90 & 72.27 \\
BLOOM-7B            & T   & 53.08 & 53.32 \\
Qwen2.5-Omni-3B     & AV  & 54.24 & 51.63  \\
MER2025     & AVT & 78.77 & 78.63  \\
\midrule
CARPO (Ours)        & AV  & \textbf{82.72} & \textbf{82.59} \\
\bottomrule
\end{tabular}
\end{table}

\subsection{Reasoning Generalization on MME-Emotion}
\label{sec:mme}

MME-Emotion stresses reasoning under non-standard conditions. Table~\ref{tab:mme} gives a compact view with the Noise-ER breakdown and the composite score of the remaining three subtasks; the complete results for all twenty-one systems and all twelve metrics are in Supplementary Table~S1, with the full analysis in Supplementary Sec.~D.1. On Noise-ER, CARPO ranks first on all three metrics, exceeding the runner-up by $+9.60$, $+5.65$, and $+13.02$ points, respectively. The margins are largest exactly where the acoustic signal is degraded, and the baselines decouple in opposite directions: Emotion-LLaMA and HumanOmni retain moderate recognition (Rec 58.4, 68.4) but produce no usable reasoning (Rea 0.0), whereas AffectGPT reasons fluently (Rea 59.5) on a collapsed percept (Rec 16.8). Correctness anchoring targets the latter failure: a rationale that stays coherent after the evidence has degraded. CARPO is the only system ranking first on both Rec and Rea, which we attribute to VA-guided consistency maintaining topological alignment under noise, whereas purely textual chains lose their anchor once the acoustic evidence degrades.

\begin{table}[!ht]
\centering
\caption{Compact results (\%) on MME-Emotion: the Noise-ER breakdown and the CoT composite of the three remaining subtasks. \textbf{Bold}/\underline{underline}/\emph{italic}: first/second/third among the listed systems. Full results for all 21 systems and 12 metrics are in Supplementary Table~S1.}
\label{tab:mme}
\scriptsize
\setlength{\tabcolsep}{3.2pt}
\begin{tabular}{lcccccc}
\toprule
 & \multicolumn{3}{c}{Noise-ER} & SA & ML-ER & FG-SA \\
\cmidrule(lr){2-4}\cmidrule(lr){5-5}\cmidrule(lr){6-6}\cmidrule(lr){7-7}
Model & Rec & Rea & CoT & CoT & CoT & CoT \\
\midrule
\multicolumn{7}{l}{\emph{Open-source models}}\\
Emotion-LLaMA    & \emph{58.40} & 0.00 & 29.20 & 13.10 & 3.10 & 2.90 \\
HumanOmni        & \underline{68.40} & 0.00 & 34.20 & 16.00 & 18.50 & 3.90 \\
AffectGPT        & 16.80 & 59.50 & 38.10 & 35.00 & 38.30 & 32.10 \\
Qwen2.5-Omni     & 24.20 & 60.10 & 42.10 & 46.30 & 38.00 & 25.70 \\
R1-Omni          & 52.00 & 67.40 & 59.70 & 44.20 & 49.60 & 29.80 \\
Audio-Reasoner   & 47.60 & \emph{80.40} & \emph{64.00} & \textbf{72.00} & \emph{59.30} & \textbf{56.60} \\
\midrule
\multicolumn{7}{l}{\emph{Closed-source models}}\\
GPT-4o           & 27.80 & 78.20 & 53.00 & 60.20 & 56.20 & \underline{43.60} \\
Gemini-2.5-Pro   & 57.60 & \underline{81.20} & \underline{69.40} & \emph{63.40} & \textbf{65.50} & 40.50 \\
\midrule
\multicolumn{7}{l}{\emph{Ours}}\\
CARPO (Ours)     & \textbf{78.00} & \textbf{86.85} & \textbf{82.42} & \underline{63.83} & \underline{63.21} & \emph{42.28} \\
\bottomrule
\end{tabular}
\end{table}

Beyond noise, CARPO ranks second on the SA composite (63.83) and on FG-SA recognition (20.40, Supplementary Table~S1), and third on the FG-SA composite (42.28), surpassed by Audio-Reasoner, whose training explicitly targets structured multi-step inference. Since these subtasks reward inference quality rather than single-label recall, the result indicates that correctness anchoring does not trade reasoning quality for accuracy. On ML-ER, CARPO reaches 63.21 on the composite, second behind Gemini-2.5-Pro. Here we read the per-cue candidate distribution $p_k$ of Definition~\ref{def:traj} as the predicted multi-label set: the VA manifold represents co-occurring emotions as proximate points rather than mutually exclusive categories, so concurrent affective states need not compete for a single categorical slot. The residual gap concentrates in clips with more than two ground-truth labels, where the bottleneck width under-represents the label cardinality (cf.\ Table~\ref{tab:width}).

\subsection{Explanation Quality on EMER/ERI}
\label{sec:emer}

On EMER/ERI (Table~\ref{tab:emer}), CARPO ranks first on Label consistency (7.840) and first on the overall average (7.875), ahead of Omni-Emotion (7.500) and Emotion-LLaMAv2 (7.220), and second on Clue (7.910), behind Omni-Emotion alone. It is the only system placed in the top two on both axes, and its lead is widest on Label, where it exceeds Emotion-LLaMAv2 by $0.70$ and Omni-Emotion by $1.06$.

The comparison between the two axes is the informative part of this table, because descriptive richness does not carry label consistency with it. The single system that exceeds CARPO on Clue loses 1.06 points on Label, and among the five best overall averages the two weakest Label scores belong to Nano-EmoX (5.780) and Emotion-LLaMA (6.250). A model can therefore enumerate many affectively plausible cues without binding them to the emotion it predicts. This is the ``right cue, wrong decision'' pattern that Sec.~\ref{sec:ablation} quantifies for the ungated variants. Hierarchical evidence distillation operates in the opposite direction: because every intermediate state must support the final decision, the cues that survive compression are causally connected to it, which is why faithfulness improves without a comparable loss of cue coverage. Detailed comparisons are in Supplementary Sec.~D.1.

\begin{table}[!ht]
\centering
\caption{EMER/ERI explanation quality (Clue/Label Overlap, LLM-judged). Parentheses: competition ranks within each column; \textbf{bold}/\underline{underline}/\emph{italic}: first/second/third. CARPO is first on Label and overall, second on Clue.}
\label{tab:emer}
\footnotesize
\setlength{\tabcolsep}{2.05pt}
\begin{tabular}{@{}llccc@{}}
\toprule
Method & Backbone & Clue $\uparrow$ & Label $\uparrow$ & Avg.\ $\uparrow$ \\
\midrule
MiniCPM-V-2.6-8B       & 7B    & 5.130 (13) & 4.740 (12) & 4.935 (13) \\
Qwen2-VL-7B            & 7B    & 6.320 (11) & 5.650 (8)  & 5.985 (9) \\
Emotion-LLaMA          & 7B    & \emph{7.830 (3)} & 6.250 (5) & 7.040 (4) \\
AffectGPT              & 7B    & 5.700 (12) & 5.490 (10) & 5.595 (12) \\
Omni-Emotion           & 7B    & \textbf{8.220 (1)} & 6.780 (4) & \underline{7.500 (2)} \\
MobileVLM V2-1.7B      & 1.4B  & 6.590 (8)  & 4.660 (13) & 5.625 (11) \\
MobileVLM V2-3B        & 2.7B  & 6.490 (9)  & 4.820 (11) & 5.655 (10) \\
R1-Omni                & 0.5B  & 7.110 (7)  & 5.540 (9)  & 6.325 (8) \\
AffectGPT (s)          & 1.5B  & 7.600 (5)  & 5.700 (7)  & 6.650 (7) \\
Nano-EmoX              & 1.5B  & \emph{7.830 (3)} & 5.780 (6) & 6.805 (5) \\
Emotion-LLaMAv2        & 7B    & 7.300 (6)  & \underline{7.140 (2)} & \emph{7.220 (3)} \\
AVERE                  & 7B    & 6.370 (10) & \emph{7.080 (3)} & 6.725 (6) \\
\midrule
CARPO (Ours)           & 7B    & \underline{7.910 (2)} & \textbf{7.840 (1)} & \textbf{7.875 (1)} \\
\bottomrule
\end{tabular}
\end{table}

\subsection{Ablation Study: Empirical Validation of the Theoretical Mechanisms}
\label{sec:ablation}

Ablations on MER2023 MER-MULTI (Table~\ref{tab:ablation}; configurations in Supplementary Sec.~E.4) test each theoretical prediction under identical training settings; every variant produces zero invalid or truncated responses, so the comparison is not confounded by decoding failures. Following the evaluation paradigm of EMO-R3~\cite{fang2026emor3} and EmotionReasoner~\cite{zhao2026emotionreasoner}, these controlled experiments establish a ``phenomenon--mechanism'' correspondence for the hypotheses of Secs.~\ref{sec:intro}--\ref{sec:method}. Full quantitative analyses are in Supplementary Sec.~D.2; we highlight the mechanism-level analysis.

\begin{table*}[!t]
	\centering
	\caption{Reward-module ablation on MER2023 MER-MULTI. $A$: correctness anchor; $S$: self-consistency; $S_{\mathrm{ext}}$: additive external-judge consistency (prior-work composition); $\varphi$: quadratic gate; $P$: peak penalty; VA: VA steps. Hard-Label Reward disables all six; Hard-Label + Indep.\ Consistency enables only $S_{\mathrm{ext}}$. $\Delta$Hit: change relative to the full model.}
	\label{tab:ablation}
	\footnotesize
	\setlength{\tabcolsep}{4pt}
	\begin{tabular}{lccccccccccc}
		\toprule
		Variant & $A$ & $S$ & $S_{\mathrm{ext}}$ & $\varphi$ & $P$ & VA & Acc $\uparrow$ & W-F1 $\uparrow$ & UAR $\uparrow$ & Hit $\uparrow$ & $\Delta$Hit \\
		\midrule
		\textbf{CARPO (Full)}            & \checkmark & \checkmark & $\times$ & \checkmark & \checkmark & \checkmark & \textbf{81.51} & \textbf{81.46} & \textbf{78.76} & \textbf{83.79} & --- \\
		Hard-Label Reward                & $\times$ & $\times$ & $\times$ & $\times$ & $\times$ & $\times$ & 77.84 & 77.91 & 74.29 & 80.16 & -3.63 \\
		Hard-Label + Indep.\ Consistency & $\times$ & $\times$ & \checkmark & $\times$ & $\times$ & $\times$ & 79.81 & 79.71 & 75.30 & 81.23 & -2.56 \\
		Anchor-Only ($A$)                & \checkmark & $\times$ & $\times$ & $\times$ & $\times$ & $\times$ & 78.59 & 78.64 & 77.08 & 82.54 & -1.25 \\
		w/o Gate ($\varphi$)             & \checkmark & \checkmark & $\times$ & $\times$ & \checkmark & \checkmark & 79.08 & 79.33 & 76.69 & 78.84 & \textbf{-4.95} \\
		w/o Peak ($P$)                   & \checkmark & \checkmark & $\times$ & \checkmark & $\times$ & \checkmark & 80.05 & 80.00 & 76.27 & 80.47 & -3.32 \\
		w/o VA                           & \checkmark & \checkmark & $\times$ & \checkmark & \checkmark & $\times$ & 78.35 & 78.50 & 75.42 & 80.79 & -3.00 \\
		\bottomrule
	\end{tabular}
\end{table*}

\runin{The correctness gate removes the incentive for coherent hallucination}
The w/o Gate variant retains $A$, $S$, and $P$ and removes only $\varphi$, testing Proposition~1 directly. It suffers the largest Hit drop of all ablations, $-4.95$ points, and, more diagnostically, it is the only variant whose Hit Rate falls \emph{below} its Accuracy (78.84 against 79.08). Because Hit is the more lenient criterion, that inversion means the variant loses precisely the samples that graded scoring would have credited: its reward is dominated by self-consistency rather than by the prediction, so it repairs easy trajectories while damaging the decisive ones. Without the gate the group-relative advantage is dominated by $S$, so a trajectory still receives a positive update signal when its outcome is wrong; the gate withdraws that signal, making process consistency an effective learning signal only where the correctness anchor already provides support.

\runin{Independent process supervision improves recognition without anchoring coherence}
The Hard-Label + Indep.\ Consistency variant reproduces the reward composition of prior emotional-reasoning RL methods: an outcome reward plus an \emph{independent} process reward, here a semantic-consistency score from a frozen general-purpose LLM judge added without any correctness conditioning. Relative to its own base, the additive judge bonus improves every metric (Accuracy 79.81 against 77.84, UAR 75.30 against 74.29, Hit 81.23 against 80.16), so an external verifier is not useless. Yet it recovers only part of the gap that correctness-anchored consistency closes from the same base, and it remains below Anchor-Only on UAR and Hit even though Anchor-Only uses no external judge at all. The comparison that isolates the gate is the w/o Gate variant above, which changes only $\varphi$ on CARPO's own consistency term; the present variant additionally swaps the internal consistency signal for an external judge, so its gap to the full model conflates signal quality with the absence of anchoring. What it does show is that additive, unanchored coherence credits surface plausibility without binding it to the prediction, consistent with the interleaved bands of Definition~1.

\runin{The peak penalty prevents deterministic collapse}
Removing $P$ lowers Accuracy and W-F1 each by 1.46 points, whereas UAR falls by 2.49 and Hit by 3.32: the loss is larger on the imbalance-sensitive metrics than on overall Accuracy. Without the penalty the policy concentrates its candidate distribution onto a single peak whenever the cues are ambiguous, and the soft transitions the VA manifold is meant to encode disappear; the term is therefore not a source of randomness but a restriction that keeps the candidate distribution flat when the evidence is not yet sufficient.

\runin{The bottleneck grounds process supervision, and its width is calibrated}
Disabling every module (Hard-Label Reward) costs 3.63 Hit points and drives UAR to 74.29, the lowest in the table: outcome feedback alone is a usable but weak signal, and its deficit is largest on the imbalance-sensitive metrics. Restoring the anchor recovers most of that gap (Anchor-Only: $-1.25$ Hit), yet a qualitative inspection of its traces reveals a recurring pattern in which a correct prediction is accompanied by broken logic or irrelevant cues, that is, ``right guess, wrong reasoning.'' The value of the bottleneck is thus not a higher peak accuracy but a shorter causal path from evidence to decision, so that process rewards are computed on decision-relevant nodes rather than on non-decision-relevant text. Table~\ref{tab:width} varies the bottleneck \emph{width}: contrary to the intuition that a richer hypothesis set preserves more affective information, widening degrades every metric, with Hit falling by 4.06 and 1.56 points and UAR by 4.85 and 4.41, markedly more than Accuracy. Three mechanisms are consistent with this pattern: a wide bottleneck re-admits the redundant modifiers distillation is meant to strip, so consistency terms are computed partly on noise nodes; placing the predicted label inside a six-way distribution is trivial, so the candidate--answer term stops discriminating grounded from ungrounded reasoning; and near-uniform cue distributions flatten the margins between adjacent emotions, a pattern consistent with the larger UAR loss. Read together with the w/o Peak result, these delineate a \emph{calibrated uncertainty window}: the penalty stops the distribution from collapsing onto a single peak, and the minimal-sufficient bottleneck stops it from dispersing over the whole label space.

\runin{The continuous manifold supplies an ordering that discrete labels cannot}
The w/o VA variant keeps the full reward composition but deletes the VA steps, so process consistency reduces to matching the discrete candidate probability. Hit falls by 3.00 points and UAR reaches 75.42, the lowest among the variants that retain the gate. That combination is acceptable on frequent emotions yet weak exactly where adjacent categories must be ordered, which is what one expects once the metric ordering of the affective margin is removed. In a discrete space, a Sadness$\rightarrow$Neutral error and a Sadness$\rightarrow$Joy error are penalized identically, whereas on the VA manifold the former is a small displacement and the latter is not.

\begin{table}[!ht]
\centering
\caption{Bottleneck-width ablation on MER2023 MER-MULTI. \emph{Width}: candidates per cue; width 6 is the full label space (no compression). $\Delta$Hit: drop relative to width 2.}
\label{tab:width}
\footnotesize
\setlength{\tabcolsep}{5pt}
\begin{tabular}{lccccc}
\toprule
Variant & Width & Acc $\uparrow$ & W-F1 $\uparrow$ & UAR $\uparrow$ & Hit $\uparrow$  \\
\midrule
\textbf{CARPO} & \textbf{2}  & \textbf{81.51} & \textbf{81.46} & \textbf{78.76} & \textbf{83.79}  \\
4-candidate & 4  & 79.08 & 79.09 & 73.91 & 79.73  \\
6-candidate & 6  & 79.32 & 79.10 & 74.35 & 82.23  \\
\bottomrule
\end{tabular}
\end{table}

\FloatBarrier
\section{Conclusion}
\label{sec:conclusion}

We identified coherent hallucination as a fundamental failure mode of RL for multimodal affective reasoning: self-consistent process rewards are paid out independently of outcome correctness. We proposed CARPO to remove it through three coupled mechanisms: hierarchical minimal-sufficient evidence distillation exposes the intermediate variables that make alignment measurable; VA-guided self-consistency with a peak penalty aligns intermediate states with the decision on a continuous affective manifold without deterministic collapse; and a correctness-anchored quadratic gate depresses the reward levels of incorrect trajectories below those of correct ones, so the two no longer interleave. Across MER2023, MER2025, MME-Emotion, and EMER/ERI, CARPO attains the best recognition and explanation quality among the compared systems, and its ablations confirm each mechanism: removing the gate is the only intervention that inverts the Hit--Accuracy ordering, exactly as the coherent-hallucination account predicts. Limitations and future directions are discussed in Supplementary Sec.~D.3.

\clearpage
\section*{LLM Usage Statement}
GPT-6.1 Sol was used to polish the manuscript's language.
Qwen2.5-Omni-7B is the research backbone, as described in the method and
experimental setup. The authors remain responsible for the scientific content and
the submitted manuscript.

\appendix
\section*{Supplementary Material}

\section{Related Work}
\label{sec:related}

This section expands the discussion summarized in Sec.~1 of the main paper along the three threads identified there: multimodal emotion recognition and reasoning, reinforcement learning for affective reasoning, and continuous affective representation with structured process supervision.

\subsection{Multimodal Emotion Recognition and Reasoning}
\label{sec:rel_mer}

Multimodal emotion recognition depends on recovering affective information distributed across language, facial behavior, and speech. Early fusion methods addressed this challenge through explicit cross-modal interactions~\cite{zadeh2017tensor}, attention over unaligned sequences~\cite{tsai2019multimodal}, and the separation of shared and modality-specific representations~\cite{hazarika2020misa}. IEMOCAP and MELD established audiovisual and conversational settings for emotion recognition~\cite{busso2008iemocap,poria2019meld}, while CMU-MOSEI and CH-SIMS advanced the related task of multimodal sentiment analysis~\cite{zadeh2018multimodal,yu2020sims}. The MER challenge series further brought multi-label recognition, modality robustness, semi-supervised learning, and large language models into a common evaluation landscape~\cite{lian2023mer,lian2025mer}. These developments strengthened affective representation learning, but categorical prediction alone leaves the evidence supporting a decision implicit.

Multimodal large language models make this evidence expressible in natural language. Joint visual-language representation learning and speech pretraining provide complementary perceptual foundations~\cite{radford2021clip,hsu2021hubert,radford2023whisper}; video-language alignment~\cite{zhang2023videollama,lin2023videollava,cheng2024videollama2}, higher-resolution visual encoding~\cite{wang2024qwen2vl,bai2025qwen25vl}, and audio-language integration~\cite{chu2024qwen2audio,tang2024salmonn,xu2025qwen25omni} extend the range of cues available to a generative model. HumanOmni brings this modeling direction to human-centric video understanding~\cite{zhao2025humanomni}. Emotion-specialized models then adapt these capabilities to affect: Emotion-LLaMA aligns emotion-specific encoders through instruction tuning~\cite{cheng2024emotionllama}, AffectGPT strengthens multimodal emotion understanding through dedicated data and modeling~\cite{lian2025affectgpt}, and Emotion-LLaMAv2 introduces multiview encoding and pre-fusion to integrate nuanced cues~\cite{peng2026emotionllamav2}. Detailed face and audio modeling in Omni-Emotion~\cite{yang2025omniemotion} and the perception-to-empathy hierarchy of Nano-EmoX~\cite{huang2026nanoemox} further broaden affective capabilities.

The shift toward explanation also changes what must be learned and evaluated. SECap and EmoVIT translate speech or visual affect into language through captioning and instruction tuning~\cite{xu2024secap,xie2024emovit}, while structured chain-of-thought training in Audio-Reasoner strengthens audio reasoning~\cite{xie2025audioreasoner}. Catch Your Emotion refines emotion perception at inference time~\cite{fang2025catch}. OV-MER removes the restriction to a fixed label vocabulary~\cite{lian2025ovmer}; EMER, EmoBench-M, and MME-Emotion assess explanations and richer forms of emotional understanding~\cite{lian2023explainable,hu2025emobench,zhang2025mme}. Nevertheless, more expressive outputs do not ensure that intermediate emotional interpretations agree with the final prediction. CARPO addresses this gap through the optimization objective, coupling explicit affective evidence and categorical decisions rather than relying on descriptive supervision alone.

\subsection{Reinforcement Learning for Affective Reasoning}
\label{sec:rel_rl}

Reinforcement learning enables reasoning behavior to be optimized against feedback beyond token-level imitation. PPO and RLHF established policy optimization from task and preference signals~\cite{schulman2017proximal,ouyang2022training}, while DPO directly optimizes preferences from paired responses~\cite{rafailov2023direct}. GRPO uses group-relative rewards to optimize sampled reasoning trajectories~\cite{shao2024deepseekmath}, supporting advances in language reasoning~\cite{deepseekai2025deepseek}, visual perception~\cite{liu2025visual}, and video reasoning~\cite{feng2025video}. In affective tasks, R1-Omni optimizes emotion accuracy and output format~\cite{zhao2025r1omni}, and AffectGPT-R1 aligns open-vocabulary predictions with emotion-wheel-based rewards~\cite{lian2025affectgptr1}. These approaches make reward design central to how a model selects and interprets affective evidence.

Process supervision provides a means of evaluating that evidence before the final answer~\cite{lightman2024verify}. EMO-R3 combines reflective visual-text consistency and emotional coherence with outcome and format rewards~\cite{fang2026emor3}, whereas EmotionReasoner uses explanation-aware rewards and emotion-polarity-oriented token weighting~\cite{zhao2026emotionreasoner}. Preference optimization offers another route to grounding explanations: AlignCap aligns speech emotion captions with human preferences~\cite{liang2024aligncap}, and AVERE's AVEm-DPO addresses spurious audiovisual cue associations and hallucinated evidence~\cite{chaubey2026avere}. Yet optimizing a process-quality proxy can diverge from the intended objective~\cite{gao2023scaling}. For affective reasoning, the resulting difficulty is especially acute: mutually consistent interpretations can support different emotion labels, allowing an incorrect trajectory to receive a high consistency reward.

The distinction between consistency and correctness motivates conditioning the process reward, and the two closest approaches differ from CARPO in where the conditioning signal originates. EmotionThinker derives a trustworthiness weight from the agreement between a \emph{learned} reasoning-quality reward and the outcome~\cite{wang2026emotionthinker}: the process score is produced by a separate model, so the weight calibrates a proxy that is itself subject to exploitation, and the composition remains a reweighting of two additive terms. DSPO instead supplies an \emph{external} prior, using a context-grounded VAD distribution together with counterfactual visual intervention to test whether an interpretation survives the removal of visual evidence~\cite{ye2026dspo}; correctness enters through the plausibility of the candidate set rather than through the label of the trajectory being scored. CARPO differs on both counts. The conditioning signal is the trajectory's own classification evidence, $A=R_{\mathrm{hard}}+\lambda R_{\mathrm{soft}}$, which requires neither a learned scorer nor an external prior, and it enters \emph{multiplicatively} rather than as a reweighting: the process term is $\varphi(A)S$ with $\varphi(A)=\min(1,A)^2$, so the additive incentive is structurally absent instead of being down-weighted. Sec.~\ref{sec:theory} makes this distinction precise by comparing the gated composition against the additive family that both prior formulations instantiate.

\subsection{Continuous Affective Representation and Structured Process Supervision}
\label{sec:rel_va}

Continuous affective representations connect discrete emotion labels through graded psychological dimensions. The circumplex locates affect along valence and arousal~\cite{russell1980circumplex}; lexical VAD norms~\cite{warriner2013norms,mohammad2025nrc} and dimensional annotation in EmoBank~\cite{buechel2017emobank} extend this perspective to language and annotation. DSPO uses this geometry to align the coverage of candidate emotions with a context-grounded prior~\cite{ye2026dspo}. CARPO uses VA geometry as a consistency interface between evidence and prediction: cue-level states and categorical decisions share a continuous representation in which their affective agreement can be measured. Soft candidate distributions preserve alternative interpretations near emotion boundaries, linking this interface to confidence regularization and uncertainty calibration~\cite{pereyra2017regularizing,guo2017calibration}.

Representational consistency must also be grounded in observable cues. Visual-language models can generate unsupported content despite fluent descriptions, as documented by object-hallucination evaluation~\cite{li2023evaluating}. Visual contrastive decoding~\cite{leng2024mitigating}, over-trust penalties and retrospection~\cite{huang2024opera}, and fine-grained corrective feedback~\cite{yu2024rlhf} address different sources of this mismatch. In emotion understanding, AVERE identifies both hallucinated audiovisual cues and spurious cue--emotion associations~\cite{chaubey2026avere}. Explanation-faithfulness studies expose a related distinction between a persuasive rationale and the information that actually determines a prediction~\cite{jacovi2020faithfulness,turpin2023unfaithful,lanham2023measuring}. Chain-of-thought prompting and self-consistency improve reasoning through intermediate generation and aggregation~\cite{wei2022chain,wang2023selfconsistency}, but agreement among sampled answers does not directly constrain the evidence-to-decision relationships within an individual trajectory.

Structured compression supplies the intermediate representation needed to impose such constraints. The information-bottleneck principle retains prediction-relevant information while restricting representational capacity~\cite{tishby1999information,alemi2017deep}. Think--Compress--Answer applies this principle to multimodal grounding by compressing extended reasoning into target-relevant context before answer generation~\cite{seo2026tca}. Two differences are worth making explicit, since CARPO builds on that structure. First, the compressed object differs: Think--Compress--Answer compresses toward a textual context that still has to be read by the answer stage, whereas CARPO compresses toward \emph{typed} intermediate variables---a VA coordinate and a candidate distribution per cue---so the retained content is numeric rather than prose. Second, the purpose differs: compression there serves answer quality, while here it serves \emph{measurability}, because a process reward can only be defined on quantities that are stable across sampled trajectories. This is what allows the three consistency terms of Sec.~2.3 of the main paper to be evaluated at explicit nodes, and it is also why the candidate-set cardinality becomes a tunable bottleneck width rather than a free formatting choice (Table~6 of the main paper).

\section{Theoretical Analysis of Correctness-Anchored Gating}
\label{sec:theory}

This section collects the theoretical results stated in Sec.~2.4 of the main paper. Recall the gated process reward of Eq.~(5) of the main paper, $R_{\mathrm{process}}(r) = \varphi(A)\,S(r)$ with $\varphi(A)=\min(1,A)^2$, the anchor of Eq.~(4), $A = R_{\mathrm{hard}} + \lambda R_{\mathrm{soft}}$ with $R_{\mathrm{hard}} \in \{0,1\}$ and $R_{\mathrm{soft}} \in [0,1]$, and the total reward of Eq.~(6), $R = A + \varphi(A)S - P_{\mathrm{peak}}$. We work on the anchor--consistency plane, writing $\Omega_{\mathrm{w}}=\{(A,S):0\le A\le\lambda,\ 0\le S\le1\}$ for the region of incorrect predictions and $\Omega_{\mathrm{c}}=\{(A,S):1\le A\le1+\lambda,\ 0\le S\le1\}$ for the region of correct ones; these are the two regions named in Definition~1 of the main paper, and they are disjoint and exhaustive up to the strip $\lambda<A<1$, which no trajectory can occupy because $R_{\mathrm{hard}}$ is binary. Throughout, $S\in[0,1]$ by construction and $\lambda\in[0,1)$; the peak penalty $P_{\mathrm{peak}}\in[0,1]$ is treated explicitly where it matters.

\begin{proposition}[Reward-landscape separation]
\label{prop:gate_supp}
Let $S\in[0,1]$ and $\lambda\in[0,1)$ with $\lambda+\lambda^2<1$, and let the anchor be $A=R_{\mathrm{hard}}+\lambda R_{\mathrm{soft}}$. We compare two compositions on the union of $\Omega_{\mathrm{w}}$ and $\Omega_{\mathrm{c}}$. The gated one is $R_{\mathrm{CARPO}}=A+\varphi(A)S$, with $\varphi(A)=\min(1,A)^2$. The additive family is $R_{h,\gamma}=h+\gamma S$, with $\gamma>0$ and outcome term $h\in\{A,\,R_{\mathrm{hard}}\}$. The member $h=A$ is the ungated variant of CARPO's own composition, i.e.\ the w/o Gate ablation of Table~5 of the main paper. The member $h=R_{\mathrm{hard}}$ is the composition adopted by prior emotional-reasoning RL methods, i.e.\ the Hard-Label + Indep.\ Consistency ablation. Then:
\setcounter{propart}{0}
\begin{enumerate}[leftmargin=2.75em,labelwidth=2.3em,labelsep=0.45em,align=left]
\pitem{prop:terminus}{Ascent terminus.} On $\Omega_{\mathrm{w}}$, $R_{\mathrm{CARPO}}$ and the member $h=A$ are strictly increasing in $A$ and non-decreasing in $S$, so steepest-ascent flow restricted to that region terminates at the corner $(A,S)=(\lambda,1)$ in both landscapes. The member $h=R_{\mathrm{hard}}$ is constant in $A$ within $\Omega_{\mathrm{w}}$ and attains its maximum there at $S=1$.
\pitem{prop:peak}{The gate lowers the peak of the incorrect region.} At $(\lambda,1)$, $R_{\mathrm{CARPO}}=\lambda+\lambda^2$ whereas the member $h=A$ gives $\lambda+\gamma$; on $\Omega_{\mathrm{w}}$ the member $h=R_{\mathrm{hard}}$ gives at most $\gamma$.
\pitem{prop:separation}{Level-band separation.} The gated composition satisfies $\max_{\Omega_{\mathrm{w}}}R_{\mathrm{CARPO}}=\lambda+\lambda^2$ and $\min_{\Omega_{\mathrm{c}}}R_{\mathrm{CARPO}}=1$. Since $\lambda+\lambda^2<1$, no level set of $R_{\mathrm{CARPO}}$ crosses from $\Omega_{\mathrm{w}}$ into $\Omega_{\mathrm{c}}$, and the reward gap is exactly $1-\lambda-\lambda^2$. By contrast the member $h=A$ interleaves if and only if $\gamma\ge 1-\lambda$, and the member $h=R_{\mathrm{hard}}$ interleaves if and only if $\gamma\ge1$; in either interleaving case Definition~1 of the main paper is satisfied.
\pitem{prop:exchange}{Exchange rate.} On $\Omega_{\mathrm{w}}$ the member $h=A$ imposes the position-independent exchange rate $(\partial R_{h,\gamma}/\partial S)/(\partial R_{h,\gamma}/\partial A)=\gamma$, whereas the gated composition imposes $A^2/(1+2AS)\le\lambda^2$, which vanishes quadratically as $A\to0$. The ascent direction of $R_{\mathrm{CARPO}}$ is therefore confined throughout $\Omega_{\mathrm{w}}$ to a wedge of half-angle $\arctan\lambda^2$ about the anchor axis, while that of the member $h=A$ has constant inclination $\arctan\gamma$.
\pitem{prop:quadratic}{Quadratic versus linear gating.} A linear gate $\varphi(A)=A$ gives $R=A(1+S)$, hence $\max_{\Omega_{\mathrm{w}}}=2\lambda$ and a process-reward cap of $\lambda$ with exchange rate $A/(1+S)\le\lambda$. It therefore still separates the bands, but only for $\lambda<\tfrac12$ and with the smaller gap $1-2\lambda$. The quadratic gate enlarges the gap to $1-\lambda-\lambda^2$ and tightens both the process-reward cap and the exchange rate by a further factor of $1/\lambda$; under the reported $\lambda$ the incorrect region earns at most $0.16$ of the consistency weight available to correct trajectories.
\pitem{prop:identity}{Identity on the correct region.} On $\Omega_{\mathrm{c}}$, $\varphi(A)=1$ exactly, hence $R_{\mathrm{CARPO}}=A+S$ and $\partial R_{\mathrm{CARPO}}/\partial S=1$: the gate imposes no accuracy--consistency trade-off where correctness is already established, and $R_{\mathrm{CARPO}}$ attains its global maximum at $(A,S)=(1+\lambda,1)$, not at $(1,1)$.
\pitem{prop:dominance}{Correctness dominance.} For any two trajectories $r,r'$ with equal peak penalty, if $r$ is incorrect and $r'$ is correct then $R_{\mathrm{CARPO}}(r')-R_{\mathrm{CARPO}}(r)\ge 1-\lambda-\lambda^2>0$. Since the GRPO group-relative advantage is a strictly increasing affine transformation of the rewards within a sampled group whenever those rewards are not all identical, coherence alone can never compensate incorrectness in the advantage ordering. For the member $h=R_{\mathrm{hard}}$ the ordering instead fails whenever $\gamma\ge1$: an incorrect trajectory with $S=1$ then outscores every correct trajectory with $S<(\gamma-1)/\gamma$.
\end{enumerate}
\end{proposition}

\runin{Proof}
\pref{prop:terminus} On $\Omega_{\mathrm{w}}$ we have $A\le\lambda<1$, hence $\varphi(A)=A^2$ and $\partial R_{\mathrm{CARPO}}/\partial A=1+2AS\ge1>0$ with $\partial R_{\mathrm{CARPO}}/\partial S=A^2\ge0$. For the member $h=A$, $\partial R_{h,\gamma}/\partial A=1>0$ and $\partial R_{h,\gamma}/\partial S=\gamma>0$. Since $\Omega_{\mathrm{w}}$ is a box and both functions are non-decreasing in each coordinate, every ascent path confined to it terminates at the maximal corner $(\lambda,1)$. For the member $h=R_{\mathrm{hard}}$, $R_{\mathrm{hard}}\equiv0$ throughout $\Omega_{\mathrm{w}}$ by definition of the incorrect region, so $R_{h,\gamma}=\gamma S$ is constant in $A$ and maximal at $S=1$.
\pref{prop:peak} Direct evaluation at $(\lambda,1)$ using $\varphi(\lambda)=\lambda^2$; for $h=R_{\mathrm{hard}}$, $\max_{\Omega_{\mathrm{w}}}\gamma S=\gamma$.
\pref{prop:separation} By \pref{prop:terminus}--\pref{prop:peak}, $\max_{\Omega_{\mathrm{w}}}R_{\mathrm{CARPO}}=\lambda+\lambda^2$. On $\Omega_{\mathrm{c}}$, $A\ge1$ gives $\varphi(A)=1$ and $R_{\mathrm{CARPO}}=A+S\ge1$, with equality at $(A,S)=(1,0)$, hence $\min_{\Omega_{\mathrm{c}}}R_{\mathrm{CARPO}}=1$. The hypothesis $\lambda+\lambda^2<1$ gives strict separation and the stated gap; since $R_{\mathrm{CARPO}}$ is continuous and the two regions are disjoint, no level value is attained in both. For $h=A$, $\max_{\Omega_{\mathrm{w}}}=\lambda+\gamma$ against $\min_{\Omega_{\mathrm{c}}}=1$, giving interleaving iff $\gamma\ge1-\lambda$. For $h=R_{\mathrm{hard}}$, $\max_{\Omega_{\mathrm{w}}}=\gamma$ against $\min_{\Omega_{\mathrm{c}}}=1$, giving interleaving iff $\gamma\ge1$.
\pref{prop:exchange} On the open set $A<1$, dividing the partial derivatives from \pref{prop:terminus} gives $A^2/(1+2AS)$, at most $\lambda^2$ because the denominator is at least $1$; the ratio for $h=A$ is $\gamma/1=\gamma$. The inclination of the ascent direction to the $A$-axis is the arctangent of that ratio.
\pref{prop:quadratic} With $\varphi(A)=A$, the gated composition becomes $R_{\mathrm{CARPO}}=A+AS=A(1+S)$, so $\max_{\Omega_{\mathrm{w}}}=2\lambda$ at $(\lambda,1)$, the process reward is capped at $\lambda S\le\lambda$, and the exchange rate is $A/(1+S)\le\lambda$; separation against $\min_{\Omega_{\mathrm{c}}}=1$ requires $2\lambda<1$. The factor $1/\lambda$ follows by comparing $\lambda^2$ with $\lambda$; the numerical value uses $\lambda$ from Sec.~\ref{sec:supp_hyper}.
\pref{prop:identity} On $\Omega_{\mathrm{c}}$, $\min(1,A)=1$ so $\varphi(A)=1$ and $R_{\mathrm{CARPO}}=A+S$, maximized over the box at $(1+\lambda,1)$.
\pref{prop:dominance} For incorrect $r$, \pref{prop:terminus}--\pref{prop:peak} give $A\le\lambda$ and $\varphi(A)S\le\lambda^2$, hence $R_{\mathrm{CARPO}}(r)\le\lambda+\lambda^2-P_{\mathrm{peak}}(r)$. For correct $r'$, $A'\ge1$ and $\varphi(A')S'\ge0$, hence $R_{\mathrm{CARPO}}(r')\ge1-P_{\mathrm{peak}}(r')$. Equal penalties give the stated bound. The advantage $\hat{A}_i$ subtracts the group mean and divides by the group standard deviation, which is a strictly increasing affine map whenever the group standard deviation is positive, so it preserves the within-group reward ordering. For $h=R_{\mathrm{hard}}$, an incorrect trajectory with $S=1$ scores $\gamma$ and a correct one with consistency $S'$ scores at least $1+\gamma S'$, so the former is no smaller iff $\gamma\ge1+\gamma S'$, i.e.\ $S'\le(\gamma-1)/\gamma$ for $\gamma\ge1$. $\blacksquare$

\runin{Consequences for the optimization landscape}
Proposition~\ref{prop:gate_supp} yields four consequences used in the main paper, all of them properties of the reward surface on the $(A,S)$ plane. First, the gate leaves the ascent terminus of the incorrect region where the additive member $h=A$ already places it, at the corner $(\lambda,1)$, and lowers that corner from $\lambda+\gamma$ to $\lambda+\lambda^2$; the coherent-hallucination region is therefore not relocated but depressed below the floor of the correct region, which is what separates the two level bands by the gap $1-\lambda-\lambda^2$ and makes Definition~1 of the main paper inapplicable to CARPO while leaving it satisfied by both additive members in the interleaving regime. Second, the suppression is hyperparameter-controlled rather than learned: the process reward available to a wrong trajectory is capped at $\lambda^2$, i.e.\ at $0.16$ under the reported $\lambda$, against a weight of exactly $1$ on correct trajectories, where the gate acts as an identity and imposes no accuracy--consistency trade-off. Third, the separation is directional as well as in level: the exchange rate between coherence and correctness collapses from the constant $\gamma$ to $A^2/(1+2AS)\le\lambda^2$, so ascent within the incorrect region is confined to a narrow wedge about the anchor axis and improving a wrong answer becomes cheap in coherence and expensive in evidence. Fourth, by \pref{prop:dominance} the separation transfers to the GRPO update: the group-relative advantage is a strictly increasing affine transformation of the within-group rewards whenever they are not all identical, so an incorrect trajectory can never be ranked above a correct trajectory of equal peak penalty on coherence grounds---a guarantee neither additive member provides in its interleaving regime. Fig.~3 of the main paper visualizes the first and third consequences.

\runin{Scope of the analysis}
The proposition is stated on the anchor--consistency plane, not in parameter space. Both $A$ and $S$ are functions of $\theta$, and the policy need not be able to vary them independently, so statements about ascent directions and level sets are properties of the reward composition rather than of the loss surface of $\mathcal{J}_{\mathrm{GRPO}}$. We make no claim about $\nabla_\theta\mathbb{E}_{r\sim\pi_\theta}[R(r)]$: for $A<1$ that gradient is $\big(1+2AS\big)\nabla_\theta A+A^2\nabla_\theta S$, whose dominant term is $O(A)$ rather than $O(A^2)$, so its decay rate depends on $\nabla_\theta A$ and does not by itself distinguish incorrect from correct trajectories. Nor does the analysis model group normalization, ratio clipping, or the KL regularizer, all of which act after the reward. What carries over to the optimization is the ordering, via \pref{prop:dominance}; whether the resulting incentive actually removes coherent-but-incorrect trajectories during training is an empirical question, addressed by the w/o Gate ablation and the Hard-Label + Indep.\ Consistency comparison in Sec.~\ref{sec:supp_ablation}.

\section{Training Algorithm}
\label{sec:supp_algorithm}

This section specifies the complete CARPO training procedure, which combines the reward terms of Secs.~2.2--2.4 of the main paper with the standard GRPO update. The framework overview and the optimization-landscape analysis appear as Figs.~2 and~3 of the main paper, respectively, and the exemplar structured trajectory as Supplementary Fig.~S1 at the end of this section.

Algorithm~\ref{alg:carpo} details one training iteration. For each multimodal input, the current policy samples a group of structured trajectories. Every trajectory is parsed into the three stages of Definition~2 of the main paper, which yields the cue set, the per-cue VA coordinates, the soft candidate distributions, the aggregated VA state, and the final prediction. These parsed quantities are exactly the inputs required by the reward terms, so no learned reward model and no external verifier is involved. The correctness anchor $A$ is computed from the hard label and the mean soft support for the ground truth, the self-consistency term $S$ from the three VA-manifold alignments, and the peak penalty $P_{\mathrm{peak}}$ from the concentration of the per-cue candidate distributions. The total reward combines them as $R = A + \varphi(A)S - P_{\mathrm{peak}}$ with $\varphi(A)=\min(1,A)^2$, so the process terms contribute to the advantage only where the anchor already provides support. Group-relative normalization and the clipped surrogate objective then follow the standard GRPO formulation. Numerical settings of the coefficients are listed in Supplementary Sec.~E.3.

\begin{algorithm}[t]
\caption{CARPO training}
\label{alg:carpo}
\begin{algorithmic}[1]
\Require multimodal inputs $x$ with ground-truth labels $y_{\mathrm{GT}}$; policy $\pi_\theta$; reference policy $\pi_{\mathrm{ref}}$; group size $G$
\Ensure optimized policy $\pi_\theta$
\State Initialize $\theta \leftarrow \theta_{\mathrm{SFT}}$
\For{each training iteration}
    \For{each input $x$}
        \State Sample $\{r_i\}_{i=1}^{G}$ from $\pi_{\theta_{\mathrm{old}}}(\cdot \mid x)$
        \For{each trajectory $r_i$}
            \State Parse $r_i$ into the three stages of Definition~2:
            \Statex \quad cue set $\mathcal{C}$, per-cue VA states $\{z_k\}$, candidate distributions $\{p_k\}$, aggregated state $z_{\mathrm{overall}}$, prediction $\hat{y}$
            \If{$r_i$ is invalid or truncated}
                \State $R(r_i) \leftarrow$ fixed negative reward; \textbf{continue}
            \EndIf
            \State $R_{\mathrm{hard}} \leftarrow \mathbb{I}(\hat{y} = y_{\mathrm{GT}})$
            \State $R_{\mathrm{soft}} \leftarrow \frac{1}{K}\sum_{k} p_k(y_{\mathrm{GT}})$
            \State $A \leftarrow R_{\mathrm{hard}} + \lambda R_{\mathrm{soft}}$ \Comment{correctness anchor}
            \State $S \leftarrow$ VA-manifold self-consistency of Eq.~(2)
            \State $P_{\mathrm{peak}} \leftarrow$ peak penalty of Eq.~(3)
            \State $\varphi(A) \leftarrow \min(1, A)^2$ \Comment{quadratic gate}
            \State $R(r_i) \leftarrow A + \varphi(A)\,S - P_{\mathrm{peak}}$
        \EndFor
        \State $\hat{A}_i \leftarrow (R(r_i) - \mathrm{mean}(\{R(r_j)\})) / \mathrm{std}(\{R(r_j)\})$
    \EndFor
    \State Update $\theta$ by maximizing $\mathcal{J}_{\mathrm{GRPO}}(\theta)$ of Eq.~(1)
    \State $\theta_{\mathrm{old}} \leftarrow \theta$
\EndFor
\end{algorithmic}
\end{algorithm}

\renewcommand{\thefigure}{S\arabic{figure}}
\setcounter{figure}{0}
\begin{figure*}[!t]
\centering
\includegraphics[width=0.65\textwidth]{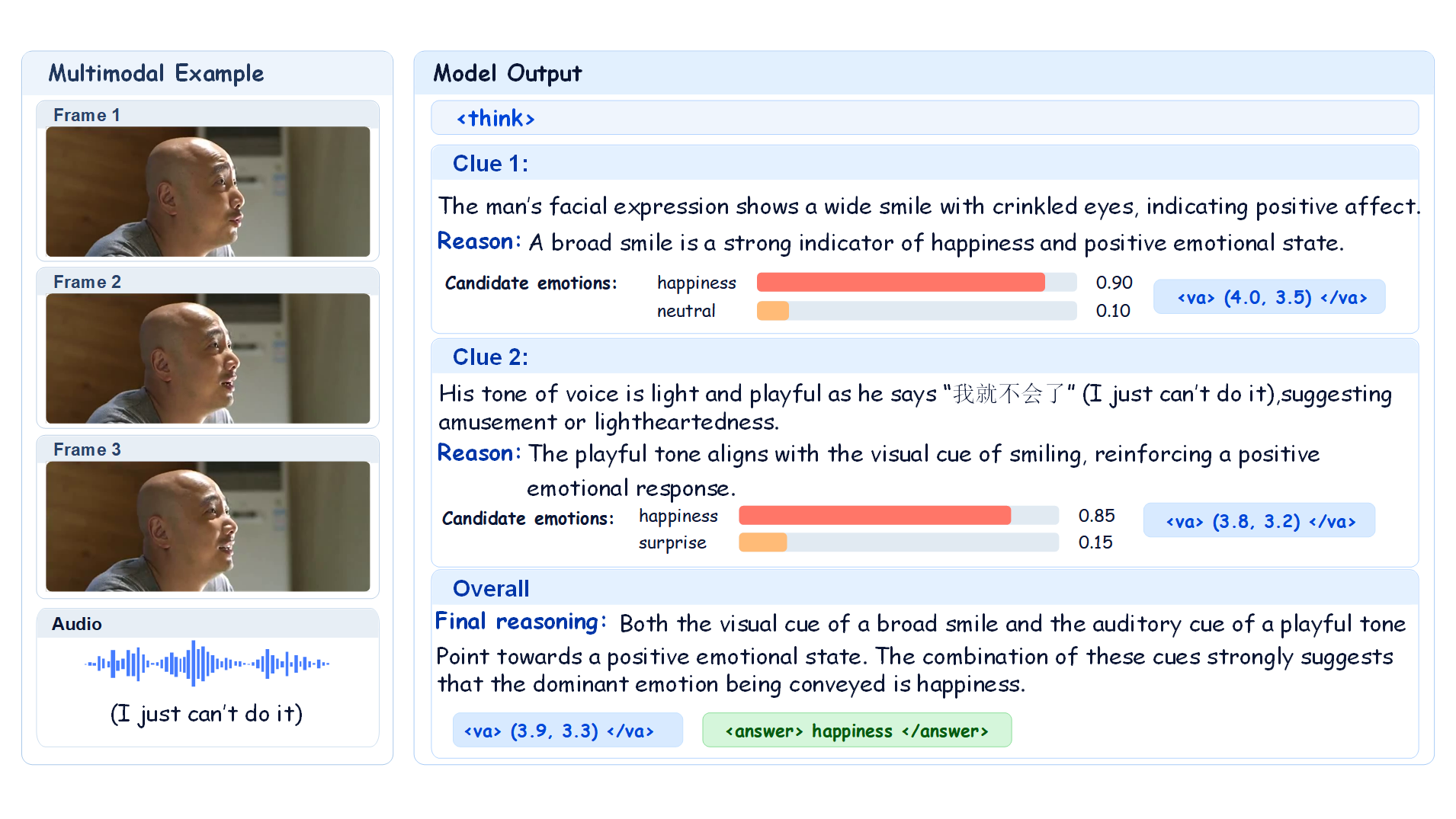}
\caption{Exemplar structured trajectory produced by CARPO (Supplementary Fig.~S1, referenced in Sec.~2.2 of the main paper). Although the transcript superficially suggests negative affect, the model anchors on the visual smile and playful prosody: each cue block emits a reason, a \texttt{<va>} tag, and a soft candidate distribution, and the overall block aggregates them into the global VA state and final answer, instantiating the three stages of Definition~2 of the main paper.}
\label{fig:trajectory_supp}
\end{figure*}

\renewcommand{\thetable}{S\arabic{table}}
\setcounter{table}{0}
\section{Full Result and Ablation Analyses}
\label{sec:supp_analyses}

This section provides the detailed quantitative analyses behind the mechanism-level analysis of Secs.~4.2--4.5 of the main paper: Sec.~\ref{sec:supp_main} covers the four benchmark suites, Sec.~\ref{sec:supp_ablation} the reward-module and candidate-width ablations, and Sec.~\ref{sec:supp_limits} limitations and future work.

\subsection{Detailed Benchmark Analyses}
\label{sec:supp_main}

\runin{MER2023 and MELD}
Table~1 of the main paper compares CARPO with ten baselines whose backbones range from 0.5B to 13B parameters. CARPO attains the best MER2023 Hit Rate (83.79\%), ahead of the strongest open-source baseline Nano-EmoX (79.09) and of AffectGPT (77.85). Two patterns are informative beyond the margin itself. First, a stronger general-purpose backbone does not close the gap: moving from MiniCPM-V-2.6 (46.67) to Qwen2.5-VL-7B (62.94) improves Hit considerably, yet still leaves a wide margin to CARPO, which indicates that the gain comes from the optimization objective rather than from representation capacity. Second, CARPO consumes only audio and visual input and never reads the transcript, yet it surpasses every trimodal (audio--visual--transcript, AVT) baseline including the 13B SALMONN (51.41). Correctness-anchored modulation therefore appears to extract affective evidence that is already present in the audiovisual signal rather than to rely on textual shortcuts; the same account explains the lead over R1-Omni (58.30), the only other AV-only RL method in the table. On MELD, where we report the Hit Rate, CARPO reaches 58.17\%, again the highest value in the table.

\runin{MER2025}
On the MER-SEMI test set of MER2025 Track~1 (Table~2 of the main paper), CARPO again ranks first, with 82.72\% ACC and 82.59\% WAF. The baselines indicate where the difficulty lies. No single modality carries sufficient affective evidence: the strongest acoustic encoder (HuBERT-large, 72.90) stays well below the trimodal official system (78.77), and a text-only model falls further behind (53.08). Substituting an omni-modal LLM does not by itself solve the problem either, since Qwen2.5-Omni-3B (54.24) scores below the acoustic baseline. Against the official AVT system, CARPO is evaluated zero-shot on MER-SEMI (it is trained only on MER2023) and still surpasses the MER2025 baseline on both metrics while consuming two modalities instead of three, which supports the transferability of the framework to a new dataset and a new label taxonomy.

\runin{MME-Emotion}
MME-Emotion evaluates the robustness of reasoning under non-standard conditions, and Table~\ref{tab:supp_mme} reports the complete results of all twenty-one systems, disaggregated into recognition (Rec), reasoning (Rea), and composite (CoT) scores over four subtasks. On Noise-ER (emotion reasoning in noisy environments) CARPO ranks first on all three metrics (Rec 78.00\%, Rea 86.85\%, and CoT 82.42\%), exceeding the runner-up by $+9.60$ (Rec, HumanOmni), $+5.65$ (Rea, Gemini-2.5-Pro), and $+13.02$ (CoT, Gemini-2.5-Pro) points, respectively. The margins are largest exactly where the acoustic signal is degraded, and the degradation pattern of the baselines is diagnostic: under noise, recognition and reasoning decouple in opposite directions. Emotion-LLaMA and HumanOmni retain moderate recognition (Rec 58.40 and 68.40) but produce no usable reasoning (Rea 0.00), whereas AffectGPT reasons fluently (Rea 59.50) on a collapsed percept (Rec 16.80). Neither failure is benign, and correctness anchoring is designed to suppress precisely the latter: a rationale that stays coherent after the evidence has degraded. CARPO is the only system that ranks first on both Rec and Rea, which we attribute to VA-guided consistency maintaining topological alignment on the affective manifold under noise interference, whereas purely textual reasoning chains lose their anchor once the acoustic evidence degrades.

Beyond noisy conditions, CARPO ranks second overall on SA-Rec (54.31\%), SA-CoT (63.83\%), and FG-SA-Rec (20.40\%), surpassed on all three by Audio-Reasoner. Since SA-CoT and FG-SA-CoT reward structured multi-step inference rather than single-label recall, these results indicate that correctness-anchored modulation does not trade reasoning quality for accuracy: the model stays competitive on semantic and fine-grained description while remaining strongest under noise.

On ML-ER (multi-label emotion recognition), CARPO achieves Rec 50.42\%, Rea 76.00\%, and CoT 63.21\%, ranking second on the composite score behind Gemini-2.5-Pro (65.50\%). This subtask requires identifying multiple concurrent affective states per clip; we leverage the per-cue candidate distribution $p_k$ (Definition~2 of the main paper) as the predicted multi-label set, and the VA manifold represents co-occurring emotions as proximate points rather than mutually exclusive categories, so concurrent affective states need not compete for a single categorical slot. The residual gap to the top-ranked system concentrates in clips with more than two ground-truth labels, where the default two-candidate bottleneck width under-represents the label cardinality; adapting this width to the expected multiplicity (cf.\ Table~6 of the main paper) is a natural extension.

\begin{table*}[!t]
\centering
\caption{Full results (\%) on MME-Emotion, referenced from Sec.~4.3 of the main paper. Rec/Rea/CoT: recognition/reasoning/composite. \textbf{Bold}/\underline{underline}/\emph{italic}: first/second/third per column (competition ranking). Upper panel: open-source; lower: closed-source models.}
\label{tab:supp_mme}
\scriptsize
\setlength{\tabcolsep}{3.2pt}
\renewcommand{\arraystretch}{1.05}
\begin{tabular}{lccccccccccccc}
\toprule
\multicolumn{2}{c}{} & \multicolumn{3}{c}{Noise-ER} & \multicolumn{3}{c}{SA} & \multicolumn{3}{c}{ML-ER} & \multicolumn{3}{c}{FG-SA} \\
\cmidrule(lr){3-5}\cmidrule(lr){6-8}\cmidrule(lr){9-11}\cmidrule(lr){12-14}
Model & Backbone & Rec & Rea & CoT & Rec & Rea & CoT & Rec & Rea & CoT & Rec & Rea & CoT \\
\midrule
\multicolumn{14}{l}{\emph{Open-source models}}\\
Qwen2-Audio      & 7B   & 38.80 & 57.60 & 48.20 & \emph{53.60} & 65.40 & 59.50 & \textbf{53.50} & 72.80 & 63.20 & \emph{19.60} & 62.50 & 41.10 \\
Audio-Reasoner   & 7B   & 47.60 & \emph{80.40} & \emph{64.00} & \textbf{62.20} & \underline{81.90} & \textbf{72.00} & 41.10 & 77.50 & 59.30 & \textbf{30.50} & \textbf{82.60} & \textbf{56.60} \\
Qwen2-VL-7B      & 7B   & 45.40 & 50.20 & 47.80 & 34.10 & 60.60 & 47.30 & 30.30 & 24.30 & 27.30 & 7.60 & 37.60 & 22.60 \\
Qwen2-VL-72B     & 72B  & 47.40 & 21.60 & 34.50 & 34.80 & 9.30 & 22.10 & 33.50 & 0.80 & 17.10 & 10.00 & 3.90 & 7.00 \\
Qwen2.5-VL-7B    & 7B   & 37.80 & 62.90 & 50.30 & 36.50 & 70.70 & 53.60 & 23.60 & 75.20 & 49.40 & 12.20 & 56.60 & 34.40 \\
Qwen2.5-VL-72B   & 72B  & 41.20 & 74.60 & 57.90 & 37.50 & \underline{81.90} & 59.70 & 31.20 & \textbf{88.60} & \emph{59.90} & 14.20 & \emph{75.80} & \underline{45.00} \\
QVQ              & 72B  & 39.60 & 72.70 & 56.20 & 43.00 & 76.20 & 59.60 & 25.20 & \emph{82.30} & 53.70 & 13.00 & 60.20 & 36.60 \\
Video-LLaVA      & 7B   & 37.60 & 22.30 & 29.90 & 35.80 & 55.80 & 45.80 & \underline{52.70} & 57.10 & 54.90 & 5.80 & 73.60 & 39.70 \\
Video-LLaMA      & 7B   & 28.00 & 38.10 & 33.00 & 31.30 & 50.70 & 41.00 & 29.60 & 68.70 & 49.20 & 14.60 & 54.60 & 34.60 \\
Video-LLaMA2     & 7B   & 45.00 & 13.00 & 29.00 & 37.60 & 27.30 & 32.50 & 40.10 & 31.00 & 35.50 & 13.00 & 41.30 & 27.20 \\
Qwen2.5-Omni     & 7B   & 24.20 & 60.10 & 42.10 & 24.60 & 68.10 & 46.30 & 11.00 & 64.90 & 38.00 & 6.20 & 45.20 & 25.70 \\
Emotion-LLaMA    & 7B   & \emph{58.40} & 0.00 & 29.20 & 26.10 & 0.10 & 13.10 & 5.70 & 0.50 & 3.10 & 5.80 & 0.00 & 2.90 \\
HumanOmni        & 7B   & \underline{68.40} & 0.00 & 34.20 & 32.10 & 0.00 & 16.00 & 34.30 & 2.70 & 18.50 & 7.80 & 0.00 & 3.90 \\
R1-Omni          & 0.5B & 52.00 & 67.40 & 59.70 & 27.80 & 60.60 & 44.20 & 23.10 & 76.20 & 49.60 & 7.60 & 51.90 & 29.80 \\
AffectGPT        & 7B   & 16.80 & 59.50 & 38.10 & 17.60 & 52.30 & 35.00 & 10.80 & 65.90 & 38.30 & 12.80 & 51.30 & 32.10 \\
\midrule
\multicolumn{14}{l}{\emph{Closed-source models}}\\
GPT-4o           & --   & 27.80 & 78.20 & 53.00 & 34.60 & \textbf{85.70} & 60.20 & 29.90 & \underline{82.50} & 56.20 & 7.60 & \underline{79.70} & \emph{43.60} \\
GPT-4.1          & --   & 32.80 & 61.30 & 47.00 & 33.80 & 74.30 & 54.00 & 35.00 & 76.20 & 55.60 & 7.40 & 70.90 & 39.10 \\
Gemini-2.0-Flash & --   & 52.40 & 67.50 & 60.00 & 42.10 & 61.10 & 51.60 & 38.30 & 71.70 & 55.00 & 11.00 & 44.00 & 27.50 \\
Gemini-2.5-Flash & --   & 54.40 & 73.20 & 63.80 & 44.20 & 55.90 & 50.10 & 38.70 & 30.10 & 34.40 & 15.20 & 47.40 & 31.30 \\
Gemini-2.5-Pro   & --   & 57.60 & \underline{81.20} & \underline{69.40} & 48.20 & 78.70 & \emph{63.40} & \emph{50.60} & 80.50 & \textbf{65.50} & 16.60 & 64.30 & 40.50 \\
\midrule
\multicolumn{14}{l}{\emph{Ours}}\\
CARPO (Ours)     & 7B   & \textbf{78.00} & \textbf{86.85} & \textbf{82.42} & \underline{54.31} & 73.34 & \underline{63.83} & 50.42 & 76.00 & \underline{63.21} & \underline{20.40} & 64.16 & 42.28 \\
\bottomrule
\end{tabular}
\end{table*}

\runin{EMER/ERI}
Table~4 of the main paper reports explanation quality under the EMER/ERI protocol for twelve open systems. CARPO ranks first on Label consistency (7.840) and first on the overall average (7.875), ahead of Omni-Emotion (7.500) and Emotion-LLaMAv2 (7.220), and second on Clue (7.910), behind Omni-Emotion alone. It is the only system placed in the top two on both axes, and its lead is widest on Label, where it exceeds Emotion-LLaMAv2 by $0.70$ and Omni-Emotion by $1.06$.

The comparison between the two axes is the informative part of this table, because descriptive richness does not carry label consistency with it. The single system that exceeds CARPO on Clue loses 1.06 points on Label, and among the five best overall averages the two weakest Label scores belong to Nano-EmoX (5.780) and Emotion-LLaMA (6.250). A model can therefore enumerate many affectively plausible cues without binding them to the emotion it predicts---the ``right cue, wrong decision'' pattern that Sec.~\ref{sec:supp_ablation} quantifies for the ungated variants. Hierarchical evidence distillation operates in the opposite direction: because every intermediate state has to support the final decision, the cues that survive compression are the ones causally connected to it, which is why faithfulness improves without a comparable loss of cue coverage.

\subsection{Detailed Ablation Analyses}
\label{sec:supp_ablation}

The following provides the full analysis of the reward-module ablation in Table~5 and the candidate-width study in Table~6 of the main paper. All variants share identical training steps and hyperparameters (Supplementary Sec.~E.4), and every variant produces zero invalid answers and zero truncated responses, so the comparison is not confounded by decoding failures.

\runin{The correctness gate removes the incentive for coherent hallucination}
Definition~1 of the main paper predicts that an independently optimized consistency reward leaves the level bands of incorrect and correct trajectories interleaved, and Proposition~1 (Supplementary Sec.~B) states that the quadratic gate $\varphi$ depresses the peak of the incorrect region below the floor of the correct one, separating the bands (Fig.~3 of the main paper). The w/o Gate variant tests this prediction directly: it retains $A$, $S$, and $P$ and removes only $\varphi$. It suffers the largest Hit drop of all ablations, $-4.95$ points, and, more diagnostically, it is the only variant whose Hit Rate falls below its Accuracy (78.84 against 79.08). Because Hit is the more lenient of the two criteria, that inversion means the variant loses precisely the samples that graded scoring would otherwise have credited: the reward it optimizes is dominated by self-consistency rather than by the prediction, so it repairs the easy trajectories while the samples it degrades determine the official score. Its W-F1 (79.33) likewise sits above its Accuracy, which points to preserved surface consistency on majority classes together with a systematically erroneous reasoning pattern on the decisive samples. Mechanistically, without the gate the group-relative advantage is dominated by $S$, so a trajectory still receives a positive update signal when its outcome is wrong. The gate withdraws that signal, and process consistency becomes an effective learning signal only where the correctness anchor already provides support.

\runin{Independent process supervision improves recognition without anchoring coherence}
The w/o Gate variant removes the gate from CARPO's own consistency term; the Hard-Label + Indep.\ Consistency variant reproduces instead the reward composition that prior emotional-reasoning RL methods adopt: an outcome reward plus an \emph{independent} process reward, here a semantic-consistency score assigned by a frozen general-purpose LLM judge of comparable scale and added to the hard-label reward without any correctness conditioning. Relative to its own hard-label base, the additive judge bonus improves every metric (Accuracy 79.81 against 77.84, UAR 75.30 against 74.29, Hit 81.23 against 80.16), so an external verifier is not useless; yet it recovers only part of the gap that correctness-anchored consistency closes from the same base (3.63 Hit and 4.47 UAR points), and it remains below Anchor-Only on UAR (75.30 against 77.08) and Hit (81.23 against 82.54) even though Anchor-Only uses no external judge at all. The comparison that isolates the gate is the w/o Gate variant above, which changes only $\varphi$ on CARPO's own consistency term; the present variant additionally swaps the internal consistency signal for an external judge, so its gap to the full model conflates signal quality with the absence of anchoring and cannot be read as a gate-only effect. What it does show is that additive, unanchored coherence credits surface plausibility without binding it to the prediction---a judge that reads only the rationale cannot distinguish coherence grounded in evidence from coherence grounded in a false premise, and its bonus reinforces both alike---consistent with the interleaved bands of Definition~1 of the main paper (Fig.~3, panel (a)). Together with the gate-isolating w/o Gate result, this supports the structural claim that unanchored compositions can interleave the two reward bands while correctness anchoring separates them; whether coherent-but-incorrect trajectories actually receive positive group-relative advantage during training is an empirical question beyond these aggregate metrics.

\runin{The peak penalty prevents deterministic collapse}
RL optimization tends toward entropy minimization, which in a subjective task surfaces as overconfident prediction at ambiguous emotion boundaries. The w/o Peak variant removes $P$ and keeps every other module. Accuracy and W-F1 each fall by 1.46 points, whereas UAR falls by 2.49 and Hit by 3.32, so the loss is larger on the imbalance-sensitive metrics than on overall Accuracy. Without the penalty the policy collapses its candidate distribution onto a single peak whenever the cues are ambiguous, and the soft transitions that the VA manifold is meant to encode disappear. Thus, the term is not a source of randomness, but rather a restriction that keeps the candidate distribution flat when the evidence is not yet sufficient.

\runin{The continuous manifold supplies an ordering that discrete labels cannot}
Discrete labels cannot express the graded, overlapping structure of affect; that is the role of the VA intermediate states. The w/o VA variant keeps the full reward composition but deletes the VA steps, so process consistency reduces to matching the discrete candidate probability while the VA and aggregation terms disappear. Hit falls by 3.00 points and UAR reaches 75.42, the lowest among the variants that retain the gate, even though its Hit Rate remains above that of the w/o Peak variant. That combination (acceptable on frequent emotions, weak exactly where adjacent categories have to be ordered) is what one expects once the metric ordering of the affective margin is removed. In a discrete space a Sadness$\rightarrow$Neutral error and a Sadness$\rightarrow$Joy error are penalized identically, whereas on the VA manifold the former is a small displacement and the latter is not.

\runin{The information bottleneck grounds process supervision, and its width is calibrated}
Hierarchical distillation is intended to make each intermediate state a minimal sufficient statistic for the final decision. Two questions follow: whether that structure is needed at all, and how wide the per-cue candidate set should be.

On the first question, the Hard-Label Reward variant disables every module and scores a trajectory solely by the binary correctness of its final answer. It loses 3.63 Hit points and 3.67 Accuracy points relative to the full model, and its UAR of 74.29 is the lowest in the table, which confirms that outcome feedback alone is a usable but weak signal, and its deficit is largest on the imbalance-sensitive metrics. Restoring the correctness anchor, which fuses the soft evidence distribution with the hard label rather than reading the label alone, recovers most of that gap: Anchor-Only is left only 1.25 Hit points below the full model, while its Accuracy improves by a marginal 0.75 points over the hard-label variant. A qualitative inspection of its reasoning traces reveals a recurring pattern in which a correct prediction is accompanied by broken logic or by references to irrelevant cues, that is, ``right guess, wrong reasoning.'' Aggregate accuracy is therefore a misleading summary of this configuration, which is precisely why Table~4 of the main paper reports explanation quality separately: a variant may retain recognition accuracy while degrading label consistency. The value of the bottleneck is thus not a higher peak accuracy but a shorter causal path from evidence to decision, so that process rewards are computed on decision-relevant nodes rather than on non-decision-relevant text.

On the second question, the cardinality of the per-cue candidate set is the \emph{width} of the bottleneck, and Table~6 of the main paper varies it from the default of 2 to 4 and to 6, where 6 is the full label space and hence no compression at all. Contrary to the intuition that a richer hypothesis set preserves more affective information, widening the bottleneck degrades every metric: Hit falls by 4.06 and 1.56 points and UAR by 4.85 and 4.41, in both cases markedly more than the corresponding Accuracy loss of 2.43 and 2.19 points. Three mechanisms are consistent with this pattern. A wide bottleneck re-admits the redundant modifiers and spurious associations that distillation is meant to strip, so probability mass spreads over hypotheses that are affectively plausible but causally irrelevant and the consistency terms of Sec.~2.3 of the main paper are computed partly on noise nodes, lowering the signal-to-noise ratio of the process reward. Wide candidates also make the candidate--answer term cheap to satisfy: placing the predicted label inside a six-way distribution requires no discriminative evidence, so that term stops distinguishing grounded from ungrounded reasoning---reward exploitation arising from excess representational freedom rather than from an exploitable reward model. Finally, when every cue carries near-uniform mass, the margins between adjacent emotions are flattened by irrelevant mass, a pattern consistent with the larger UAR loss and with the imbalance-sensitive degradation that deterministic collapse produces at the opposite extreme.

Read together with the w/o Peak variant, these results delineate a \emph{calibrated uncertainty window}. The peak penalty stops the candidate distribution from collapsing onto a single peak, and the minimal-sufficient bottleneck stops it from dispersing over the whole label space; the uncertainty that CARPO maintains is therefore bounded ambiguity---flat enough to respect affective ambiguity, narrow enough to remain causally sufficient. The two widened settings differ in a diagnostic way: at width 6 the model recovers part of the Hit gap (82.23 against 79.73) while its UAR stays low (74.35), because a full-width candidate set degenerates into an unconstrained soft distribution and partly reverts to plain distribution matching. The dominant effect is thus the abandonment of minimal compression rather than the exact width, which is what Definition~2 of the main paper requires: $(v_k,p_k)$ should be a \emph{minimal} sufficient statistic, not merely a sufficient one.

\subsection{Limitations and Future Work}
\label{sec:supp_limits}

Two limitations qualify the conclusions of the main paper. First, although recognition is evaluated on four benchmarks, the reward-module and bottleneck-width ablations are conducted on a single benchmark under one training configuration, so the mechanism-level findings have not been replicated across datasets. Second, the continuous-space and bottleneck-width analyses are empirical rather than a proof that each intermediate state is a minimal sufficient statistic, and the comparison spans backbones of different capacities, so margins against individual baselines conflate the objective with representation capacity. Future work will test correctness anchoring on other subjective reasoning tasks, such as value alignment and aesthetic judgment, and will extend the landscape analysis from the reward surface to policy-space dynamics.

\section{Experimental Details and Comparison Methods}
\label{sec:experimental_details}

\subsection{Datasets and Metrics}
\label{sec:supp_datasets}
We evaluate on four benchmarks. (1)~MER2023~\cite{lian2023mer}, the core benchmark for multimodal emotion recognition, evaluated on its official MER-MULTI test set, for which we report the official Hit Rate (the average Level-1 score over five emotion rounds) and Accuracy, noting that Hit is a graded, partial-credit metric and therefore a more lenient criterion than exact-match Accuracy; (2)~MER2025 Track~1~\cite{lian2025mer}, the latest emotion classification challenge, evaluated on its official MER-SEMI test set, for which we report accuracy (ACC) and weighted average F1 (WAF); (3)~MME-Emotion~\cite{zhang2025mme}, a comprehensive reasoning benchmark covering noisy environments, semantic understanding, multi-label recognition, and fine-grained emotions, for which we report recognition (Rec), reasoning (Rea), and chain-of-thought composite (CoT) scores; and (4)~EMER/ERI~\cite{lian2023explainable}, an evaluation of emotion explanation quality. Since free-form explanations require semantic-level assessment, we follow the official protocol and adopt the Clue/Label Overlap metric of Emotion-LLaMA~\cite{cheng2024emotionllama}, which employs GPT-3.5-Turbo as an automatic judge: Clue Overlap measures the agreement between the reasoning clues and the human-verified reference clues, whereas Label Overlap assesses the accuracy of the inferred emotion. Both scores are therefore LLM-judged rather than human-rated, and the same judge and protocol are used for all compared systems. As a cross-dataset check we additionally report the Hit Rate on MELD~\cite{poria2019meld}.

\subsection{Comparison Methods}
\label{sec:supp_baselines}
We compare against three families of methods. (1)~\emph{General multimodal models}: large vision--language models (Qwen2-VL-7B/72B~\cite{wang2024qwen2vl}, Qwen2.5-VL-7B/72B~\cite{bai2025qwen25vl}, QVQ~\cite{qwen2024qvq}, MiniCPM-V-2.6-8B~\cite{yao2024minicpm}, MobileVLM V2-1.7B~\cite{chu2024mobilevlm}), omni-modal models (Qwen2.5-Omni~\cite{xu2025qwen25omni}, SALMONN~\cite{tang2024salmonn}), and video--language models (Video-LLaVA~\cite{lin2023videollava}, Video-LLaMA~\cite{zhang2023videollama}, Video-LLaMA2~\cite{cheng2024videollama2}); (2)~\emph{emotion-specific supervised fine-tuning (SFT) models}: Emotion-LLaMA~\cite{cheng2024emotionllama}, Emotion-LLaMAv2~\cite{peng2026emotionllamav2}, AffectGPT~\cite{lian2025affectgpt}, Nano-EmoX~\cite{huang2026nanoemox}, Omni-Emotion~\cite{yang2025omniemotion}, HumanOmni~\cite{zhao2025humanomni}, and AVERE~\cite{chaubey2026avere}; and (3)~\emph{RL-enhanced reasoning models}: R1-Omni~\cite{zhao2025r1omni} and Audio-Reasoner~\cite{xie2025audioreasoner}. On MME-Emotion and EMER/ERI we additionally include five closed-source systems (GPT-4o~\cite{openai2024gpt4o}, GPT-4.1~\cite{openai2025gpt41}, Gemini-2.0-Flash~\cite{google2025gemini}, and Gemini-2.5-Flash/Pro~\cite{comanici2025gemini25}). All comparison numbers are taken from the public results reported in the respective papers or from official leaderboards, so that the comparison is reproducible.

\subsection{Implementation and Hyperparameters}
\label{sec:supp_hyper}
CARPO is built on Qwen2.5-Omni-7B and takes audio and video as input, with the video frames and the audio track supplied as separate inputs. The policy is initialized from a supervised checkpoint trained on MER2023 and adapted with low-rank updates rather than full fine-tuning. GRPO training uses a sampled trajectory group per input and a Kullback--Leibler regularization toward the reference policy. The correctness anchor of Eq.~(4) of the main paper balances hard-label correctness with the mean soft ground-truth support through the coefficient $\lambda$; the peak penalty of Eq.~(3) activates above the threshold $\tau_{\mathrm{peak}}$ with linear ramp width $w_{\mathrm{peak}}$. The main MER2023 experiment is evaluated on the official MER-MULTI test set. Invalid or truncated trajectories receive a fixed negative reward.

Table~\ref{tab:supp_hyperparameters} collects the reported settings. The GRPO group size $G$ is the number of responses sampled per video, so the $16$ responses per optimizer step correspond to $4$ videos $\times$ $G=4$; the two entries describe the same sampling budget at different granularities. Optimization uses AdamW with a linearly decaying learning rate and no warmup. All ablation runs share the same schedule and the same number of training steps, which keeps the optimization trajectory identical across variants up to the reward composition. Rollouts are generated with nucleus sampling at unit temperature. Candidate distributions at or below the threshold incur no peak penalty; above it, the penalty grows linearly. Under the reported anchor coefficient, the gate caps the consistency weight of any incorrect trajectory at $\lambda^2$, i.e., at most 16\% of the weight available to correct trajectories. The output format and values are illustrated in Supplementary Fig.~S1.

\begin{table}[!ht]
\centering
\caption{Reported CARPO training, optimization, and reward settings.}
\label{tab:supp_hyperparameters}
\footnotesize
\setlength{\tabcolsep}{2.9pt}
\begin{tabular}{@{}lc@{}}
\toprule
Setting & Value \\
\midrule
\multicolumn{2}{l}{\emph{Model and data}}\\
Backbone & Qwen2.5-Omni-7B \\
Input modalities & Audio, video \\
Training set & MER2023 \\
Adaptation & low-rank (DoRA) \\
\midrule
\multicolumn{2}{l}{\emph{Optimization}}\\
Optimizer & AdamW ($\beta_1{=}0.9$, $\beta_2{=}0.999$) \\
Weight decay / grad.\ clip & 0.01 / 1.0 \\
Learning rate (initial $\to$ final) & $5\times10^{-5} \to 5\times10^{-7}$ \\
Schedule / warmup & linear / none \\
Videos per optimizer step & 4 \\
Responses per optimizer step & 16 \\
\midrule
\multicolumn{2}{l}{\emph{GRPO and generation}}\\
Group size $G$ (responses per video) & 4 \\
KL coefficient $\beta$ & 0.04 \\
Clip range $\epsilon$ & 0.2 \\
Temperature / top-$p$ & 1.0 / 0.9 \\
\midrule
\multicolumn{2}{l}{\emph{Reward}}\\
Soft-evidence weight $\lambda$ & 0.4 \\
Peak threshold $\tau_{\mathrm{peak}}$ & 0.90 \\
Peak ramp width $w_{\mathrm{peak}}$ & 0.10 \\
Candidate emotions per cue & 2 \\
Invalid/truncated trajectory reward & $-1$ \\
\bottomrule
\end{tabular}
\end{table}

\subsection{Ablation Configurations}
\label{sec:supp_ablation_config}
To verify the theoretical validity of each component of CARPO, we conduct a systematic ablation on the MER-MULTI test set of MER2023. Following the evaluation paradigm of EMO-R3~\cite{fang2026emor3} and EmotionReasoner~\cite{zhao2026emotionreasoner}, this configuration empirically tests, through controlled experiments, the core theoretical hypotheses advanced in Secs.~1 and~2 of the main paper, thereby establishing a ``phenomenon--mechanism'' correspondence. All ablation variants keep identical training steps and hyperparameters, which ensures comparability.

The reward-component ablation in Table~5 of the main paper compares the full method with hard-label reward, hard-label reward plus an independent semantic-consistency score, Anchor-Only, w/o Gate, w/o Peak, and w/o VA. The independent score is produced by a frozen general-purpose LLM judge of comparable scale and added to the hard-label outcome reward. The w/o Gate variant retains the internal consistency score and other reward components while removing the quadratic gate; w/o Peak removes the peak penalty; w/o VA removes the VA steps and their geometric consistency terms. The candidate-width study in Table~6 of the main paper compares two, four, and six candidates per cue. All variants are trained for the same number of steps under the settings of Sec.~\ref{sec:supp_hyper}. Supplementary Sec.~D.2 provides the full result analysis.

\subsection{Prompt Template}
\label{sec:supp_prompt}
A generic system message establishes an audiovisual assistant role and carries no task-specific instruction. The user message supplies the video and its audio track as separate inputs and asks for the strongest conveyed emotion among the six MER2023 categories (neutral, anger, happiness, worry, sadness, surprise). It prescribes two steps: first collect $K\in\{2,3\}$ observable cues from facial expression, body movement, interaction, scene events, tone, or speech content, assigning each a VA coordinate and a candidate emotion; then estimate an overall affective state from the per-cue coordinates and their connections, and derive the final label. These two steps realize the three stages of Definition~2 of the main paper, with cue extraction and affective mapping emitted together per cue.

The user message is reproduced below in a monospaced font. Wrapping is
automatic, so only the paragraph and list boundaries of the original template
are preserved; square-bracketed items are placeholders filled by the policy.

{\scriptsize\ttfamily\setlength{\parindent}{0pt}%
\setlength{\parskip}{2pt}\raggedright
Watch the full video and listen to its audio, and identify the strongest emotion conveyed. The final emotion labels include: neutral, anger, happiness, worry, sadness, and surprise. Please follow the following steps:

1. Collect 2 to 3 obvious observable cues from facial expressions, body movements, interaction behaviors, scene events, tone or speech content, assign continuous valence and arousal (VA) coordinates to each cue based on the current observed cues and VA information, and infer the candidate emotion that this cue might represent.

2. Estimate the overall VA state by comprehensively analyzing the VA coordinates of each cue and their connections. Finally, analyze all cues and candidate emotions, and through final reasoning, infer the final emotion.

Note: The assigned continuous valence and arousal (VA) coordinates use the following ranges: valence ranges from -5 (unpleasant) to 5 (pleasant); arousal ranges from 0 (calm) to 5 (activated).

Output requirements:

- Return only one complete <think>...</think> block. Start with <think> and end with </think>, with no text before or after it.

- Inside the block, use plain-text field names. The only other tags allowed are <va>...</va> and <answer>...</answer>.

- Write two or three cue blocks, numbered Cue 1:, Cue 2:, and, if needed, Cue 3:.

- For every cue, list exactly two different emotion labels in Candidate emotions. Both probabilities must be between 0.05 and 0.95 inclusive and must sum to 1.0. Give the second candidate a meaningful positive probability based on the observed cue. Do not use probabilities 0 or 1.

\medskip
<think>\\
Cue 1: [Observable cue from the video or audio]\\
<va>(V1, A1)</va>\\
Reason: [Reasoning based on this observed cue and its VA coordinates]\\
Candidate emotions: [label1: probability1, label2: probability2]

......

Overall:\\
Final reasoning: [Comprehensive reasoning based on all cues and candidate emotions]\\
<va>(overall V, overall A)</va>\\
<answer>one lowercase emotion label</answer>\\
</think>
\par}

Table~\ref{tab:supp_prompt_fields} maps each emitted field to the symbol it instantiates and to the reward term that consumes it, so the template can be read directly against Eqs.~(2)--(6) of the main paper.

\begin{table}[!ht]
\centering
\caption{Emitted fields, the quantities they instantiate, and their consumers. Term indices refer to Eq.~(2) of the main paper: 1 = VA--answer, 2 = candidate--answer, 3 = VA--aggregation.}
\label{tab:supp_prompt_fields}
\footnotesize
\setlength{\tabcolsep}{4pt}
\begin{tabular}{lll}
\toprule
Field & Symbol & Consumed by \\
\midrule
\texttt{Cue k:} & $c_k\in\mathcal{C}$ & Def.~2, cue set \\
\texttt{<va>} per cue & $z_k \equiv v_k$ & Eq.~(2), term 3 \\
\texttt{Candidate emotions:} & $p_k$ & Eq.~(2), term 2; \\
 & & Eqs.~(3), (4) \\
\texttt{<va>} overall & $z_{\mathrm{overall}}$ & Eq.~(2), terms 1, 3 \\
\texttt{<answer>} & $\hat{y}$ & Eq.~(2), terms 1, 2; \\
 & & Eq.~(4) \\
\bottomrule
\end{tabular}
\end{table}

Three format constraints make the reward computable and keep the bottleneck calibrated. Valence is confined to $[-5,5]$ (unpleasant to pleasant) and arousal to $[0,5]$ (calm to activated), fixing the VA domain and hence $D_{\max}$ of Eq.~(2). Each cue must list exactly two distinct candidate labels, which fixes the bottleneck width studied in Table~6 of the main paper. Their probabilities must lie in $[0.05,0.95]$ and sum to one, so no cue may emit a degenerate distribution; the peak penalty of Eq.~(3) then discourages the over-concentration that remains admissible above $\tau_{\mathrm{peak}}$. The two mechanisms are complementary rather than redundant: the format excludes certainty outright, while the penalty grades the residual confidence. Fig.~S1 shows a populated instance of this template.

\begingroup
\emergencystretch=1em
\setlength{\bibsep}{0.5pt plus 0.5pt minus 0.5pt}
\bibliographystyle{ieeenat_fullname}
\bibliography{ref}
\endgroup

\end{document}